\ifdefined\pdfminorversion\pdfminorversion=7\fi
\documentclass[10pt,letterpaper]{article}
\usepackage[T1]{fontenc}
\PassOptionsToPackage{table}{xcolor}

\usepackage[pagenumbers]{agilab}
\renewenvironment{figure*}[1][t]{\begin{figure}[!htbp]}{\end{figure}}
\renewenvironment{table*}[1][t]{\begin{table}[!htbp]}{\end{table}}

\usepackage{amsmath}
\usepackage{amssymb}
\usepackage{mathtools}
\usepackage{amsthm}

\usepackage{amsmath,amsfonts,bm}

\def\eqref#1{equation~\ref{#1}}

\def\1{\bm{1}}

\DeclareMathAlphabet{\mathsfit}{\encodingdefault}{\sfdefault}{m}{sl}
\SetMathAlphabet{\mathsfit}{bold}{\encodingdefault}{\sfdefault}{bx}{n}

\usepackage{graphicx}
\usepackage{booktabs}
\usepackage{multirow}
\usepackage{tabularx}
\usepackage{pifont}
\usepackage[most]{tcolorbox}
\usepackage{algorithm}
\usepackage{algpseudocode}
\usepackage{wrapfig}
\usepackage{adjustbox}
\usepackage{float}
\usepackage{capt-of}

\definecolor{theorembg}{RGB}{247,247,247}

\newtheoremstyle{grayplain}
    {0pt}
    {0pt}
    {\itshape}
    {0pt}
    {\bfseries}
    {.}
    {0.5em}
    {}

\theoremstyle{grayplain}

\newtheorem{graytheorem}{Theorem}[section]
\newtheorem{grayproposition}{Proposition}[section]

\tcolorboxenvironment{graytheorem}{
    enhanced,
    unbreakable,
    colback=theorembg,
    colframe=theorembg,
    boxrule=0pt,
    arc=2mm,
    outer arc=2mm,
    left=2mm,
    right=2mm,
    top=1.5mm,
    bottom=1.5mm,
    before skip=8pt,
    after skip=8pt
}

\tcolorboxenvironment{grayproposition}{
    enhanced,
    unbreakable,
    colback=theorembg,
    colframe=theorembg,
    boxrule=0pt,
    arc=2mm,
    outer arc=2mm,
    left=2mm,
    right=2mm,
    top=1.5mm,
    bottom=1.5mm,
    before skip=8pt,
    after skip=8pt
}

\theoremstyle{plain}

\newtheorem{lemma}{Lemma}

\usepackage[pagebackref,breaklinks,colorlinks,allcolors=wagiblue]{hyperref}

\definecolor{tablelightblue}{RGB}{217,217,255}

\definecolor{pricerow}{RGB}{255,242,248}

\newcommand{\tabledoublerule}{%
    \specialrule{0.45pt}{0pt}{1.2pt}%
    \specialrule{0.45pt}{0pt}{0pt}%
}

\newcommand{\cmark}{%
    \raisebox{-0.05ex}{\scalebox{1.15}{\ding{51}}}%
}
\newcommand{\xmark}{%
    \raisebox{-0.05ex}{\scalebox{1.15}{\ding{55}}}%
}

\graphicspath{{Figures/}}

\makeatletter
\renewcommand{\paragraph}{\@startsection{paragraph}{4}{\z@}%
    {1.5ex plus 0.5ex minus .2ex}{-1em}{\normalsize\bfseries}}
\makeatother

\newcommand{\methodname}{\textsc{PRICE}}
\newcommand{\fullact}{\textsc{Full}}
\newcommand{\cacheact}{\textsc{Cache}}

\newcommand{\papertitle}{PRICE: Propagation-Risk-Informed Dynamic Diffusion Caching under Exact Compute Budgets}
\title{\papertitle}
\author{Zekai Yu, Tong Zhao, Chi Zhang}
\wagilogo{\includegraphics[height=0.27in]{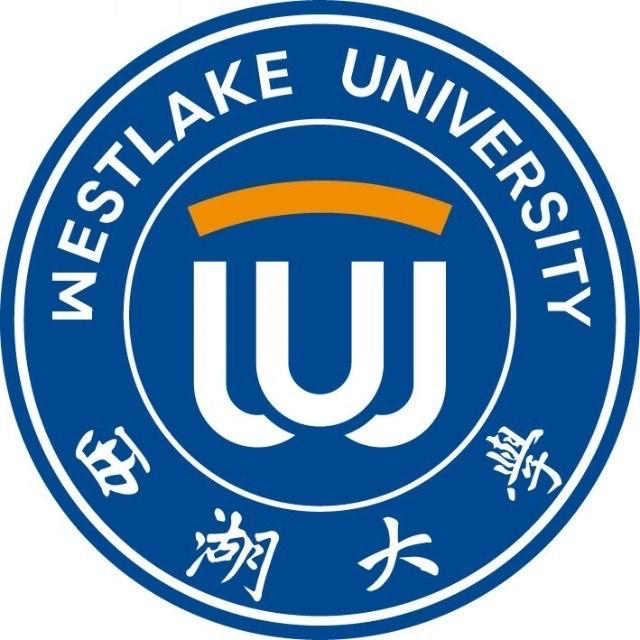}}
\hypersetup{
  pdftitle={PRICE: Propagation-Risk-Informed Dynamic Diffusion Caching under Exact Compute Budgets},
  pdfauthor={Zekai Yu, Tong Zhao, Chi Zhang}
}

\begin{document}

\vspace*{-0.50in}%
\wagibanner
\vspace{8pt}

\begin{tcolorbox}[
  colback=wagiblue!4,
  colframe=wagiblue!40,
  boxrule=0.6pt,
  arc=10pt,
  left=22pt,
  right=22pt,
  top=11pt,
  bottom=10pt,
  before skip=0pt,
  after skip=0pt
]
  {\centering
    {\LARGE\bfseries \papertitle\par}
    \vspace{13pt}
    {\large
      Zekai Yu\textsuperscript{1,2}\qquad
      Tong Zhao\textsuperscript{1,3}\qquad
      Chi Zhang\textsuperscript{1,\ensuremath{\dagger}}\par}
    \vspace{8pt}
    {\normalsize
      \textsuperscript{1}AGI Lab, Westlake University\quad
      \textsuperscript{2}Fudan University\quad
      \textsuperscript{3}Zhejiang University\par}
    \vspace{9pt}
    {\large
      \href{https://github.com/Westlake-AGI-Lab/PRICE}{%
        \textcolor{red}{\texttt{https://github.com/Westlake-AGI-Lab/PRICE}}}\par}
  }
  \vspace{11pt}
  \centerline{\large\bfseries Abstract}
  \vspace{6pt}
  {\itshape\noindent Diffusion caching accelerates sampling by reusing features across denoising steps. Given a target compute budget, a caching policy must decide which steps should use full computation and which can reuse the cache. Existing adaptive caching methods often make this decision based on local signals, such as the difference between adjacent steps. However, the goal of caching is to preserve the final output of full computation, and a small local error does not always lead to a small final error. Our single-step caching experiments show that similar local errors can have very different final effects depending on where they occur in the denoising process. Motivated by this observation, we propose \methodname{} (\textbf{P}ropagation-\textbf{R}isk-\textbf{I}nformed \textbf{C}aching under \textbf{E}xact Budgets), a training-free method that estimates this final effect from the local discrepancy, solver step size, and downstream propagation. At each step, it compares the estimated risk with offline reference risks for the remaining steps and adjusts the threshold to the remaining reuse quota.  On FLUX.1-dev, Qwen-Image, and Wan2.1, \textbf{\methodname{}} achieves $\boldsymbol{5.24\times}$, $\boldsymbol{6.87\times}$, and $\boldsymbol{3.49\times}$ acceleration, respectively, while better preserving full computation outputs than representative caching baselines and maintaining competitive perceptual quality.%
\par}
\end{tcolorbox}

\begingroup
  \renewcommand{\thefootnote}{}
  \footnotetext[0]{\textsuperscript{\ensuremath{\dagger}}\,Corresponding author.}
\endgroup
\vspace{14pt}

\noindent\begin{minipage}{\textwidth}
  \centering
  \captionsetup{skip=7pt}
  \includegraphics[width=0.96\linewidth]{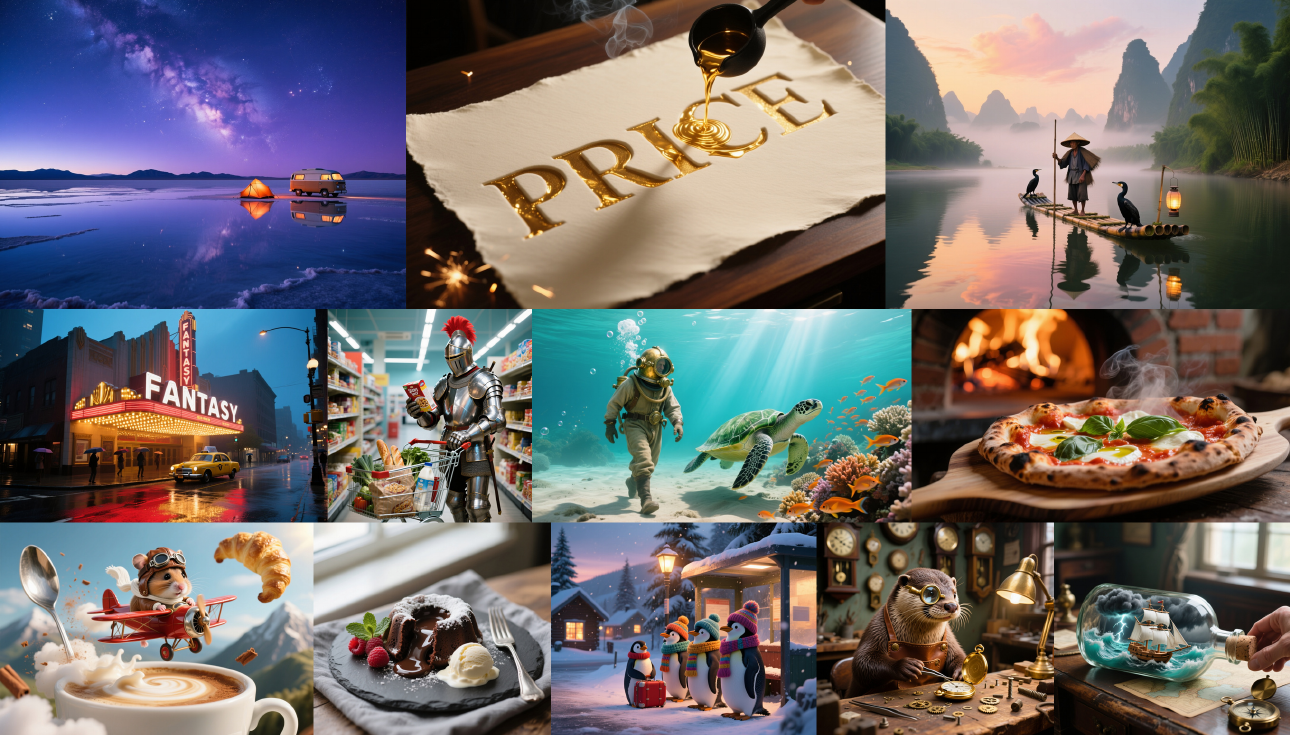}
  \captionof{figure}{%
    Qwen-Image samples generated by PRICE with $3.78\times$
    acceleration under a fixed full-computation budget across diverse prompts.
  }
  \label{fig:teaser}
\end{minipage}
\clearpage

\section{Introduction}
\label{sec:intro}

Diffusion models~\citep{sohl2015deep,ho2020denoising,song2021scorebased}
and flow matching~\citep{lipman2023flow,liu2023flow} have driven progress in
visual generation. Early image diffusion models commonly used U-Net
backbones~\citep{rombach2022high,ronneberger2015u,liu2023instaflow}, while recent models increasingly adopt
diffusion transformers (DiTs)~\citep{peebles2023scalable,esser2024scaling}.
Their ability to scale has supported image and video models demonstrating impressive fidelity and video temporal coherence~\citep{flux2024,labs2025flux1kontextflowmatching,wan2025wan,wu2025qwen,opensora}.  Despite these advances, generating a sample still requires repeated forward
passes through a large network. This cost grows with image resolution and
video length, making inference speed a major obstacle to practical use.

Feature caching reduces this cost by reusing intermediate features that remain
similar across nearby denoising steps. It avoids repeated computation without
retraining the model or changing the sampling grid.
DeepCache~\citep{ma2024deepcache} demonstrated this approach in U-Net models,
and FORA~\citep{selvaraju2024fora} applies feature reuse to diffusion
transformers. TaylorSeer~\citep{liu2025reusing} goes beyond direct reuse by
predicting features through Taylor expansions. Other methods adapt when the
cache is refreshed: TeaCache~\citep{liu2025timestep} estimates output changes
from modulated input features, MagCache~\citep{ma2025magcache} models changes
in residual magnitudes, and DiCache~\citep{bu2026dicache} monitors shallow-layer
features online. 
These methods show that features need not be recomputed at every step, but
deciding where reuse is appropriate remains central to preserving generation
quality. 

\begin{figure}[!htbp]
    \centering
    \includegraphics[width=\linewidth]{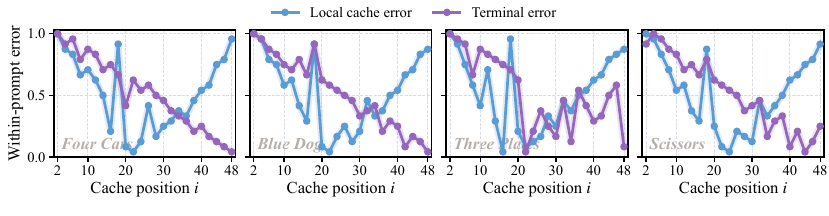}
    \caption{
        Local and final errors when caching at only one position $i$ in a
        50-step FLUX.1-dev trajectory. Each panel uses a different prompt;
        all other steps use full computation. Positions with small local
        errors do not necessarily produce small deviations in the final output.
    }
    \label{fig:local-vs-terminal-error}
\end{figure}

Adaptive caching policies typically compare a local discrepancy measure with a
prescribed threshold, as in TeaCache~\citep{liu2025timestep}.
However, similar local errors at different denoising steps can have different
effects on the final output. An error introduced by reuse is scaled by the
solver update and then propagates through subsequent denoising steps.
Our single-step caching experiment in Figure~\ref{fig:local-vs-terminal-error}
illustrates this mismatch: local and final errors can rank reuse positions
differently, and small local errors can yield large final deviations. Under a fixed compute budget, a decision based only on local
similarity may therefore reuse features at a step where full computation would
better preserve the final output. The allocation decision needs an estimate of how the error will propagate through the rest of the trajectory. The decision also depends on how many reuse steps remain to be allocated.
An estimated error may be acceptable when many steps must still reuse the
cache, but avoidable when fewer reuse steps are needed and better opportunities
are expected later. The threshold should therefore change with both the
remaining denoising steps and the number of reuse decisions still required
to meet the budget.

Therefore, we propose \methodname{}
(\textbf{P}ropagation-\textbf{R}isk-\textbf{I}nformed \textbf{C}aching under
\textbf{E}xact Budgets), a training-free method for this task.
We first analyze how cache errors propagate through discrete sampling updates.
This motivates a risk score that estimates
the final effect of cache reuse. We compute the score using the current state's
change since the last full evaluation, the solver step size, and local sensitivity
estimated offline. It estimates the error rather than providing a
guaranteed bound, and requires no extra full evaluations during sampling. At each step, \methodname{} compares the score with reference scores collected
offline for the chosen budget. It uses only reference scores from the remaining
steps and adjusts the threshold to the reuse quota still needed. The current
sample determines the risk score, while the reference scores describe the
opportunities expected over the rest of the trajectory. After each decision,
the remaining quota and eligible positions are updated. Feasibility rules
force full computation or reuse when the remaining budget requires it.
The policy thus adapts to each sample while meeting its budget exactly.
Figure~\ref{fig:teaser} shows Qwen-Image samples generated with \methodname{}.

Empirically, \methodname{} attains the best results among current
state-of-the-art caching methods on FLUX.1-dev
(Table~\ref{tab:reconstruct}). Comprehensive experiments on FLUX.1-dev,
Qwen-Image, and Wan2.1 demonstrate consistent improvements over static and
online caching baselines in reconstruction fidelity under matched
computation, including a $+0.42$~dB PSNR gain over the strongest baseline at
the $6.87\times$ Qwen-Image acceleration tier.
Our contributions are summarized as follows:

\begin{samepage}
\begin{itemize}
\item We derive a propagation analysis on how cache errors affect the final output and derive a risk score combining local discrepancy, solver scaling, and
downstream propagation.

\item We propose a dynamic caching rule that allocates reuse according to terminal risk and remaining opportunities, with feasibility rules ensuring the requested NFE
budget for every trajectory.
\item Experiments on FLUX.1-dev~\citep{flux2024}, Qwen-Image~\citep{wu2025qwen}, and Wan2.1~\citep{wan2025wan} show  improved reconstruction fidelity over the compared
caching methods under matched compute budgets.
\end{itemize}
\end{samepage}

\section{Related Work}
\label{sec:related}

\paragraph{Diffusion Model Acceleration.}
Numerical solvers reduce the number of network evaluations through more accurate
integration~\citep{zhao2026dyweight,wang2025adaptivestochasticcoefficientsaccelerating,tong2025learning}. Examples include
DDIM~\citep{song2021denoising},
DPM-Solver~\citep{lu2022dpm,lu2025dpm}, iPNDM~\citep{zhang2023fast}, and
UniPC~\citep{zhao2023unipc}. AMED-Solver learns
trajectory corrections for few-step ODE sampling~\citep{zhou2024fast}.
Other approaches train generators for fewer steps: consistency
models~\citep{song2023consistency,lu2025simplifying,frans2025one} learn consistent outputs
along probability-flow trajectories, Distribution Matching Distillation matches
a student's output distribution to that of a diffusion teacher~\citep{yin2024one,zhao2026edmd},
and MeanFlow trains an average-velocity field for one-step generation without
a pretrained teacher~\citep{geng2025mean}.

\paragraph{Caching in Diffusion Models.}
SeaCache and SenCache guide feature reuse using spectral evolution and feature
sensitivity, respectively~\citep{chung2026seacache,Haghighi_2026_CVPR}.
MeanCache constructs average-velocity approximations~\citep{gao2026meancache}.
ERTACache~\citep{peng2026ertacache} decomposes cache-induced error into feature
shift and step amplification, and combines offline reuse scheduling with
timestep adjustment and closed-form residual error rectification.
Another line of work refines the approximation at cached steps:
GOC~\citep{qiu2025acceleratingdiffusiontransformergradientoptimized}
corrects cached steps with gradients measured between cached and recomputed
features, aligned with inflection points of the trajectory, and
HiCache~\citep{feng2026hicache} replaces the Taylor basis of forecasting
methods~\citep{liu2025reusing} with scaled Hermite polynomials. Both refine
\emph{how} cached features are used, which is complementary to deciding
\emph{which} steps receive full computation.
Trajectory-level methods explicitly organize cache placement:
ECAD uses evolutionary search~\citep{aggarwal2026evolutionary},
LeMiCa constructs a lexicographic minimax caching path~\citep{NEURIPS2025_bfa0d4d1},
BudCache addresses budget-constrained step-level selection~\citep{lei2026budgetconstrained},
and the concurrent BAG~\citep{zhao2026bag} distills offline-searched schedules
into a learned gate that meets an exact budget online.
Unlike a fixed schedule, \methodname{} uses the current sample and the remaining
budget to select reuse steps online. Its score accounts for error propagation,
and each sample meets the requested NFE budget without schedule search or
training.

\begin{figure*}[t]
    \centering

    \includegraphics[
        width=\textwidth,
        trim=0 30bp 0 72bp,
        clip
    ]{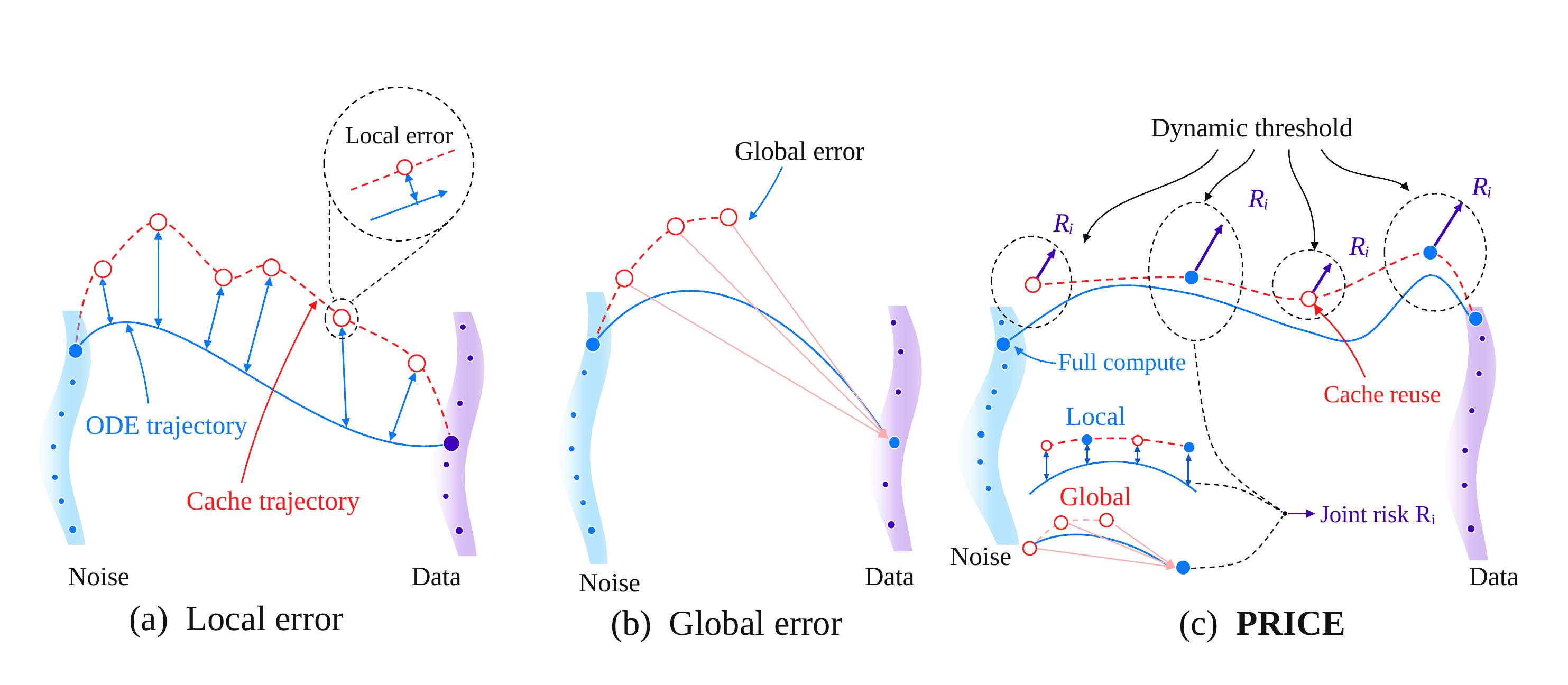}

    \vspace{-3pt}
    \small
    \caption{
        \textbf{Overview of PRICE.}
        \textbf{(a)} Local error measures the immediate effect of cache reuse.
        \textbf{(b)} The solver step size and later denoising steps determine
        its effect on the final output.
        \textbf{(c)} \methodname{} combines these factors into a risk score
        $R_i$. The threshold depends on reference risks for the remaining steps and the remaining budget, choosing full computation (blue) or
        cache reuse (red).
    }

    \label{fig:price-overview}
\end{figure*}

\section{Method}
\label{sec:method}

\subsection{Preliminaries}
\label{sec:method-preliminaries}

\paragraph{Diffusion Models.}
Let $\mathbf x_0\sim p_{\mathrm{data}}$ and
$\boldsymbol\epsilon\sim\mathcal N(\mathbf 0,\mathbf I)$. Diffusion models
construct the state at noise level $t$ as
\begin{equation}
    \mathbf x_t=\alpha_t\mathbf x_0+\sigma_t\boldsymbol\epsilon,
    \label{eq:price-diffusion-parameterization}
\end{equation}
where the signal and noise schedules $\alpha_t,\sigma_t$ cover continuous
and discrete diffusion~\citep{song2021scorebased,ho2020denoising,kingma2021variational}.
We use optimal-transport flow matching~\citep{lipman2023flow,liu2023flow},
with $\alpha_t=1-t$ and $\sigma_t=t$ for $t\in[0,1]$, and sample via
\begin{equation}
    \mathrm d\mathbf x_t
    =v_\theta(\mathbf x_t,t,\mathbf c)\,\mathrm dt,
    \label{eq:price-flow-ode}
\end{equation}
where $\mathbf c$ denotes the text prompt.

\paragraph{Diffusion Transformers.}
At step $i$, write $\mathbf x_i =\mathbf x_{t_i}$ and
$\mathbf v_i =v_\theta(\mathbf x_i,t_i,\mathbf c)$.
A DiT~\citep{peebles2023scalable} embeds the latent as
$\mathbf y_i^0=\mathcal P_\theta(\mathbf x_i,t_i,\mathbf c)$, then applies
$D$ blocks combining attention, MLPs, residual connections, and conditioning:
\[
    \mathbf y_i^\ell
    =\bigl(\mathcal B_\ell\circ\mathcal B_{\ell-1}\circ\cdots\circ
    \mathcal B_1\bigr)(\mathbf y_i^0,t_i,\mathbf c),
    \qquad \ell=1,\ldots,D.
\]
The composition acts on the features, with $t_i$ and $\mathbf c$ held fixed
across all blocks. The output head $\mathcal O_\theta$, including final
normalization and projection, yields the velocity
$\mathbf v_i=\mathcal O_\theta(\mathbf y_i^D,t_i,\mathbf c)$.

\paragraph{Residual Caching in DiTs.}
Following feature reuse across timesteps~\citep{liu2025timestep,ma2024deepcache},
\methodname{} stores the stack's hidden-state residual at each \fullact{}
step and reuses it at \cacheact{} steps. With $q(i)<i$ denoting the most
recent \fullact{} step,
\begin{equation}
    \mathbf r_i=\mathbf y_i^D-\mathbf y_i^0,\qquad
    \widetilde{\mathbf y}_i^D=\mathbf y_i^0+\mathbf r_{q(i)},\qquad
    \widetilde{\mathbf v}_i=\mathcal O_\theta(\widetilde{\mathbf y}_i^D,t_i,\mathbf c).
    \label{eq:price-residual}
\end{equation}
The input embedding and output head still run; a \cacheact{} step skips only
the $D$ blocks.

\subsection{Problem Setup}
\label{sec:price-problem-setup}

We consider sampling on a fixed $T$-step grid $\{t_i\}_{i=0}^{T}$.
At each step, a caching policy $\pi$ chooses between full computation
($z_i=0$) and cache reuse ($z_i=1$). The choice is made before the current
full evaluation, using information already available, such as the current
state, cached features, and remaining budget. To measure the effect of caching, we compare the cached trajectory
$\widetilde{\mathbf x}_i$ with the full-computation trajectory
$\mathbf x_i^\star$, using the same prompt, initial noise, and solver.
Their deviation is $\Delta_i=\|\widetilde{\mathbf x}_i-\mathbf x_i^\star\|_2$,
with $\Delta_0=0$. 

The budget allows exactly $B\in\{3,\ldots,T\}$ full evaluations, leaving
$M=T-B$ steps for cache reuse. We always use full computation at the first
two steps and the last step, so reuse is allowed only at
$i\in\mathcal E=\{2,\ldots,T-2\}$.
We seek a policy that minimizes the deviation at the final step:
\begin{equation}
    \begin{aligned}
        & \min_{\pi}\mathbb E[\Delta_T],\quad\text{s.t.}\quad
        z_i\in\{0,1\},\qquad
        \sum_{i=0}^{T-1}(1-z_i)=B, \\
        & \text{where }i=0,\ldots,T-1,\qquad z_i=0\quad\text{for }i\notin\mathcal E.
    \end{aligned}
    \label{eq:price-budgeted-online-selection}
\end{equation}
The expectation measures average deviation from the full-computation output. The budget constraint
applies separately to each trajectory, so an allocation cannot compensate for exceeding the budget
on one sample by using fewer full evaluations on another. We use the risk score below to guide
online decisions for this objective.

\subsection{Propagation-Risk-Informed Dynamic Caching}
\label{sec:price-dynamic-caching}

\begin{figure}[t]
    \centering
    \begin{minipage}[b]{0.285\linewidth}
        \centering
        \includegraphics[width=\linewidth]{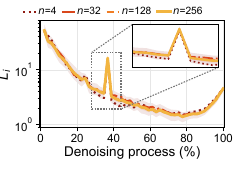}
    \end{minipage}\hfill
    \begin{minipage}[b]{0.39\linewidth}
        \centering
        \includegraphics[width=\linewidth]{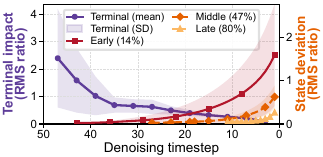}
    \end{minipage}\hfill
    \begin{minipage}[b]{0.285\linewidth}
        \centering
        \includegraphics[width=\linewidth]{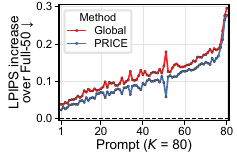}
    \end{minipage}
    \caption{
        \textbf{Left:} Local sensitivity estimated from $4$ to $256$
        calibration trajectories exhibits nearly identical temporal variation.
        \textbf{Middle:} Equal-RMS, cache-aligned interventions produce strongly
        position-dependent terminal effects and downstream deviations.
        \textbf{Right:} Across 80 prompts randomly sampled from PartiPrompts~\citep{yu2022scaling}, the suffix-adaptive threshold of \methodname{} generally reduces
        the LPIPS increase over Full-50 relative to a fixed global quantile constructed from the
        same risk bank.
    }
    \label{fig:price-observations}
    \vspace{-0.5em}
\end{figure}

To address Eq.~(\ref{eq:price-budgeted-online-selection}), \methodname{} combines
local discrepancy, solver scaling, and downstream propagation into a risk score.
A dynamic caching rule compares this risk with the remaining
opportunities and quota (Figures~\ref{fig:local-vs-terminal-error}
and~\ref{fig:price-observations}).

\paragraph{Local Discrepancy Estimation.}
Residual reuse error depends on the displacement from the cached anchor and
the denoiser's sensitivity along the trajectory. On a full-computation
calibration set $\mathcal C$ with $K=|\mathcal C|$ trajectories, we record
denoiser input--output pairs $(\mathbf v_i^{(k)},\mathbf x_i^{(k)})$ for each $k\in\mathcal C$.
We estimate local sensitivity at each timestep using the median adjacent secant:
\begin{equation}
    L_i=\operatorname{Median}_{k\in\mathcal C}
    \left[
    \frac{\|\mathbf v_i^{(k)}-\mathbf v_{i-1}^{(k)}\|_2}
    {\max(\|\mathbf x_i^{(k)}-\mathbf x_{i-1}^{(k)}\|_2,\varepsilon)}
    \right].
    \label{eq:price-offline-sensitivity}
\end{equation}
Here $\varepsilon>0$ is a small numerical stabilizer. We compute local sensitivity
once per model--scheduler pair and freeze it before evaluation.
In Figure~\ref{fig:price-observations} (left), estimates from
$n=4,32,128$, and $256$ FLUX trajectories follow the same temporal profile.
This stability across calibration sizes suggests that a small offline set
suffices to estimate $L_i$.

Local sensitivity is shared across trajectories, but the displacement from the
cached anchor depends on the current sample and its previous cache decisions.
Before the expensive forward pass, \methodname{} measures this displacement as
$d_i=\|\mathbf x_i-\mathbf x_{q(i)}\|_2$. The anchor is the state at the most
recent full evaluation, when the cached residual was refreshed. Combining this
displacement with the precomputed local sensitivity $L_i$ gives an estimate of
the local discrepancy:
\begin{equation}
    S_i=L_i d_i
    \approx \left\|\mathbf v_i-\mathbf v_{q(i)}\right\|_2.
    \label{eq:price-local-proxy}
\end{equation}

\paragraph{From Cache Error to Terminal Risk.}
A local error alone does not determine terminal deviation: errors injected at different steps
experience different solver scaling and future propagation.  To isolate this
effect, Figure~\ref{fig:price-observations} (middle) applies equal-RMS, cache-aligned
interventions at different denoising positions. Their terminal impacts differ substantially,
confirming that the same local perturbation can be amplified differently by the remaining
trajectory.

For the paired trajectories in Section~\ref{sec:price-problem-setup}
(Euler updates; higher-order error terms in Appendix~\ref{app:additional-theory};
for multistep solvers such as the UniPC solver used for Wan2.1, we set $h_i$ to the adjacent $\sigma$ difference),
\refstepcounter{equation}\label{eq:price-paired-discrete-trajectories}%
we have $\mathbf x_{i+1}^\star=\mathbf x_i^\star+h_i v_\theta(\mathbf x_i^\star,t_i,\mathbf c)$
and $\widetilde{\mathbf x}_{i+1}=\widetilde{\mathbf x}_i+h_i\widetilde{\mathbf v}_i$~\textup{(\theequation)}.
Assume the full denoiser is
$\Lambda_i$-Lipschitz at step $i$, and let $E_i$ bound the actual local output perturbation
introduced by a cache action,
$\|\widetilde{\mathbf v}_i-v_\theta(\widetilde{\mathbf x}_i,t_i,\mathbf c)\|_2\leq E_i$.
Adding and subtracting $v_\theta(\widetilde{\mathbf x}_i,t_i,\mathbf c)$ yields the one-step
recursion
\begin{equation}
    \Delta_{i+1}\leq
    \left(1+|h_i|\Lambda_i\right)\Delta_i+z_i|h_i|E_i.
    \label{eq:price-error-recursion}
\end{equation}

\begin{grayproposition}
\label{thm:price-terminal-bound}
Under the conditions above and $\Delta_0=0$, the deviation between the cached and full-computation
discrete trajectories satisfies
\[
    \Delta_T\leq
    \sum_{i=0}^{T-1}z_i
    \underbrace{E_i}_{\text{local error}}
    \underbrace{|h_i|}_{\text{solver scale}}
    \underbrace{\prod_{j=i+1}^{T-1}\left(1+|h_j|\Lambda_j\right)}_{\text{downstream propagation}}.
\]
Thus, the terminal contribution of a cache perturbation factorizes into its local magnitude, the
solver coefficient at the injection step, and the sensitivity accumulated over subsequent steps.
The proof is given in Appendix~\ref{app:gronwall-proof}.
\end{grayproposition}

The true $E_i$ and future $\Lambda_j$ are unavailable at decision time.  We therefore
replace them by the causal proxy $S_i$ and the precomputed local sensitivity $L_j$, obtaining
\begin{equation}
    w_i=\prod_{j=i+1}^{T-1}\left(1+|h_j|L_j\right),
    \qquad
    R_i:=
    \underbrace{S_i}_{\text{local}}
    \underbrace{|h_i|}_{\text{injection}}
    \underbrace{w_i}_{\text{propagation}}.
    \label{eq:price-terminal-risk}
\end{equation}
Here $w_i$ is precomputed backward with $w_{T-1}=1$, while $R_i$ is evaluated online.

\paragraph{Allocation under an Exact Budget.}
The acceptable risk depends on the lower-risk opportunities expected later
and the number of cache actions still required. For each target
full-computation budget $B$, \methodname{} runs a deterministic uniform schedule
on a small calibration set disjoint from evaluation. We record the risk at
each eligible position before taking the prescribed action, then freeze the
resulting budget-specific bank:
\begin{equation}
    \mathbf R^{(B)}=[R_{k,j}^{(B)}]_{k\in\mathcal C,\,j\in\mathcal E}
    \in\mathbb R^{K\times|\mathcal E|}.
    \label{eq:price-risk-bank}
\end{equation}
Each budget has its own bank because it changes the cache anchors and the
resulting risk distribution. 

Before deciding at $i\in\mathcal E$, the controller maintains the remaining cache quota
$m_i=M-\sum_{j<i,\,j\in\mathcal E}z_j$ and the remaining eligible suffix
$\mathcal E_i=\{j\in\mathcal E:j\geq i\}$.  Let $n_i=|\mathcal E_i|$ and $p_i=m_i/n_i$.
\methodname{} pools calibration risks from this suffix and sets the threshold
at the quantile corresponding to the fraction of steps that must still reuse
the cache:
\begin{equation}
    \widehat F_{i:}^{(B)}(a)=
    \frac{1}{Kn_i}\sum_{k=1}^{K}\sum_{j\in\mathcal E_i}
    \mathbb I[R_{k,j}^{(B)}\leq a],
    \qquad
    \tau_i=\left(\widehat F_{i:}^{(B)}\right)^{-1}(p_i).
    \label{eq:price-suffix-threshold}
\end{equation}
Here, $(\widehat{F}_{i:}^{(B)})^{-1}$ denotes the generalized inverse (quantile function) of the empirical CDF; equivalently, $\tau_i$ is the smallest risk level $a$ such that $\widehat{F}_{i:}^{(B)}(a) \geq p_i.$
The complete
policy is
\begin{equation}
    z_i=
    \begin{cases}
        0, & i\notin\mathcal E\ \text{or}\ m_i=0,\\
        1, & i\in\mathcal E\ \text{and}\ m_i=n_i,\\
        \mathbb I[R_i\leq\tau_i], & 0<m_i<n_i.
    \end{cases}
    \label{eq:price-action-rule}
\end{equation}
Figure~\ref{fig:price-observations} (right) compares this suffix-adaptive rule with a fixed
global threshold $\tau=\widehat F^{-1}(m/n)$ constructed from the same risk bank, where $m$ is
the total cache quota and $n$ is the number of eligible positions.
Across 80 prompts, updating the quantile with the remaining quota and eligible
suffix generally produces a smaller LPIPS increase over Full-50.
Appendix~\ref{app:algorithms} gives the complete offline and online procedures.

\section{Experiments}
\label{sec:experiments}

\begingroup
\begin{table}[!b]
\centering
\setlength{\abovecaptionskip}{2pt}
\setlength{\belowcaptionskip}{5pt}
\caption{Reference-free image quality on \textbf{FLUX.1-dev} and
\textbf{Qwen-Image}. Speedups are from Table~\ref{tab:reconstruct}.
Blue rows denote PRICE (best: bold; second best: underlined).}
\label{tab:generation_quality}
\begin{minipage}[t]{0.487\linewidth}
\centering
\scriptsize
\setlength{\tabcolsep}{1pt}
\renewcommand{\arraystretch}{1.18}
\begin{tabular}{@{}
>{\raggedright\arraybackslash}m{\dimexpr0.355\linewidth-\tabcolsep\relax}
>{\centering\arraybackslash}m{\dimexpr0.115\linewidth-2\tabcolsep\relax}
*{3}{>{\centering\arraybackslash}m{\dimexpr0.1325\linewidth-2\tabcolsep\relax}}
>{\centering\arraybackslash}m{\dimexpr0.1325\linewidth-\tabcolsep\relax}@{}}
\toprule
\multicolumn{6}{c}{\textbf{FLUX.1-dev} $1024{\times}1024$} \\
\midrule
\textbf{Method} & \shortstack{\textbf{Speed}\\$\uparrow$} & \shortstack{\textbf{Cycle}\\\textbf{Reward}\\$\uparrow$} & \shortstack{\textbf{HPS}\\\textbf{v2.1}\\$\uparrow$} & \shortstack{\textbf{CLIP-B}\\$\uparrow$} & \shortstack{\textbf{CLIP-L}\\$\uparrow$} \\
\midrule
\textbf{Full-50} & 1.00$\times$ & 0.8682 & 0.3027 & 31.289 & 27.647 \\
\midrule
SeaCache $(\delta=0.49)$ & 3.23$\times$ & \textbf{0.8744} & \textbf{0.2997} & 31.186 & \underline{27.475} \\
SenCache $(\delta=609)$ & 3.26$\times$ & 0.8725 & 0.2961 & \textbf{31.269} & 27.426 \\
\rowcolor{tablelightblue}
\textbf{PRICE $(B=15)$} & 3.23$\times$ & \underline{0.8732} & \underline{0.2966} & \underline{31.225} & \textbf{27.497} \\
\midrule
SeaCache $(\delta=0.29)$ & 2.25$\times$ & 0.8576 & 0.3009 & 31.248 & \underline{27.522} \\
SenCache $(\delta=256)$ & 2.25$\times$ & \underline{0.8616} & \textbf{0.3012} & \underline{31.251} & 27.496 \\
\rowcolor{tablelightblue}
\textbf{PRICE $(B=21)$} & 2.26$\times$ & \textbf{0.8685} & \underline{0.3010} & \textbf{31.277} & \textbf{27.563} \\
\bottomrule
\end{tabular}
\end{minipage}\hfill
\begin{minipage}[t]{0.487\linewidth}
\centering
\scriptsize
\setlength{\tabcolsep}{1pt}
\renewcommand{\arraystretch}{1.18}
\begin{tabular}{@{}
>{\raggedright\arraybackslash}m{\dimexpr0.355\linewidth-\tabcolsep\relax}
>{\centering\arraybackslash}m{\dimexpr0.115\linewidth-2\tabcolsep\relax}
*{3}{>{\centering\arraybackslash}m{\dimexpr0.1325\linewidth-2\tabcolsep\relax}}
>{\centering\arraybackslash}m{\dimexpr0.1325\linewidth-\tabcolsep\relax}@{}}
\toprule
\multicolumn{6}{c}{\textbf{Qwen-Image} $1024{\times}1024$} \\
\midrule
\textbf{Method} & \shortstack{\textbf{Speed}\\$\uparrow$} & \shortstack{\textbf{Cycle}\\\textbf{Reward}\\$\uparrow$} & \shortstack{\textbf{HPS}\\\textbf{v2.1}\\$\uparrow$} & \shortstack{\textbf{CLIP-B}\\$\uparrow$} & \shortstack{\textbf{CLIP-L}\\$\uparrow$} \\
\midrule
\textbf{Full-50} & 1.00$\times$ & 1.4548 & 0.3064 & 32.837 & 29.187 \\
\midrule
TaylorSeer $(S=12)$ & 6.88$\times$ & 0.2060 & 0.1997 & 29.133 & 25.916 \\
ERTACache $(B=7)$ & 6.88$\times$ & \underline{1.1147} & \underline{0.2580} & \underline{32.072} & \underline{28.396} \\
\rowcolor{tablelightblue}
\textbf{PRICE $(B=7)$} & 6.87$\times$ & \textbf{1.3723} & \textbf{0.2706} & \textbf{32.731} & \textbf{29.041} \\
\midrule
TaylorSeer $(S=5)$ & 3.78$\times$ & 1.3502 & \underline{0.2814} & 32.402 & 28.584 \\
ERTACache $(B=13)$ & 3.78$\times$ & \underline{1.4214} & \textbf{0.3013} & \underline{32.868} & \underline{28.945} \\
\rowcolor{tablelightblue}
\textbf{PRICE $(B=13)$} & 3.78$\times$ & \textbf{1.4252} & 0.2804 & \textbf{32.912} & \textbf{29.417} \\
\bottomrule
\end{tabular}
\end{minipage}
\end{table}

\endgroup

\subsection{Experimental Setup}
\paragraph{Models and Baselines.}

We evaluate \methodname{} on two text-to-image models,
FLUX.1-dev~\citep{flux2024} (50 steps, $1024^2$) and
Qwen-Image~\citep{wu2025qwen} (50 steps, $1024^2$),
and on the Wan2.1-1.3B text-to-video model~\citep{wan2025wan}
(50-step UniPC~\citep{zhao2023unipc}, $832{\times}480$, 65 frames).
To evaluate fidelity at a given computation budget, we compare with Vanilla
step reduction and seven representative caching methods:
TeaCache~\citep{liu2025timestep}, TaylorSeer~\citep{liu2025reusing},
SeaCache~\citep{chung2026seacache}, MagCache~\citep{ma2025magcache},
SenCache~\citep{Haghighi_2026_CVPR}, BudCache~\citep{lei2026budgetconstrained}, and
ERTACache~\citep{peng2026ertacache}.

\paragraph{Evaluation protocol and metrics.}
We evaluate one image per DrawBench prompt (200 prompts)~\citep{saharia2022photorealistic}
and videos on 100 carefully curated VBench prompts~\citep{huang2024vbench}
(Appendix~\ref{app:wan-more-qualitative}). Reconstruction fidelity to paired
50-step outputs is measured by LPIPS~\citep{zhang2018unreasonable},
SSIM~\citep{wang2004image}, and PSNR. Reference-free image metrics include
CycleReward~\citep{bahng2025cycle}, HPS~v2.1~\citep{wu2023human}, and
CLIP-B and CLIP-L~\citep{radford2021learning}. For videos, we report seven
reference-free VBench dimensions; standard evaluation of the other nine
requires the official prompt suite. Efficiency is measured by the number of expensive transformer
evaluations (NFE), FLOPs where applicable, end-to-end latency, and speedup over the 50-step model.  For each baseline, we retain its official inference
procedure and vary only its budget-controlling hyperparameter to match the target NFE as closely as
possible; dynamic methods are compared at their realized mean NFE, whereas \methodname{} satisfies
the requested budget for every sample. \methodname{} is calibrated once
per model on 32 prompts, sampled uniformly at random from
PartiPrompts~\citep{yu2022scaling} for the image models and disjoint from the
evaluation prompts; all calibration outputs are frozen before evaluation.
Full settings are provided in Appendix~\ref{app:experimental-settings}.

\begin{table*}[t]
\centering
\caption{Quantitative comparison in text-to-image generation on
\textbf{FLUX.1-dev} and \textbf{Qwen-Image}
(best: bold; second best: underlined). $^\dagger$ERTACache on FLUX.1-dev
uses a cache schedule re-calibrated for the 50-step grid
(Appendix~\ref{app:baseline-settings}).}
\label{tab:reconstruct}

\setlength{\tabcolsep}{4.2pt}
\renewcommand{\arraystretch}{0.88}
\setlength{\aboverulesep}{0.18ex}
\setlength{\belowrulesep}{0.18ex}
\setlength{\cmidrulesep}{0.18ex}

\resizebox{\linewidth}{!}{%
\begin{tabular}{
l|
>{\centering\arraybackslash}m{1.70cm}|
>{\centering\arraybackslash}m{1.70cm}|
>{\centering\arraybackslash}m{1.70cm}
>{\centering\arraybackslash}m{1.70cm}
>{\centering\arraybackslash}m{1.70cm}|
>{\centering\arraybackslash}m{1.70cm}
>{\centering\arraybackslash}m{1.70cm}
>{\centering\arraybackslash}m{1.70cm}
}
\toprule
\multirow{2}{*}{\textbf{Method}} &
\multirow{2}{*}{\raisebox{-0.7ex}{\shortstack{\textbf{Extra}\\\textbf{Search}}}} &
\multirow{2}{*}{\raisebox{-0.7ex}{\shortstack{\textbf{Mean}\\\textbf{NFE}}}} &
\multicolumn{3}{c|}{\textbf{Acceleration}} &
\multicolumn{3}{c}{\textbf{Reconstruction Quality}} \\
\cmidrule(lr){4-6}\cmidrule(l){7-9}
&&& \mbox{\textbf{FLOPs(T)} $\downarrow$} & \mbox{\textbf{Latency(s)} $\downarrow$} &
\textbf{Speed} $\uparrow$ & \textbf{LPIPS} $\downarrow$ &
\textbf{SSIM} $\uparrow$ & \textbf{PSNR} $\uparrow$ \\
\tabledoublerule

\multicolumn{9}{c}{\rule{0pt}{2.7ex}\textbf{FLUX.1-dev} $1024{\times}1024$} \\[0.25ex]
\midrule
\textbf{Original: 50 steps} & \xmark & 50 & 2976.00 & 17.66 & 1.00$\times$ & -- & -- & -- \\

\midrule
\emph{Vanilla 9 steps} & \xmark & 9 & 535.68 & 3.27 & 5.40$\times$ & 0.5026 & 0.6200 & 14.527 \\
TeaCache $(\delta=1.20)$ & \xmark & 9 & 536.23 & 3.36 & 5.26$\times$ & 0.4656 & 0.6541 & 15.656 \\
TaylorSeer $(S=10)$ & \xmark & 9 & 536.81 & 4.88 & 3.62$\times$ & 0.3846 & 0.6767 & 16.686 \\
SeaCache $(\delta=0.96)$ & \xmark & 9 & 536.22 & 3.37 & 5.24$\times$ & 0.2998 & \underline{0.7582} & 19.736 \\
MagCache $(K=5,\delta=2.01)$ & \xmark & 9 & 536.22 & 3.47 & 5.09$\times$ & 0.3428 & 0.7179 & 19.455 \\
SenCache $(\delta=2896)$ & \xmark & 9 & 536.23 & 3.37 & 5.24$\times$ & \underline{0.2939} & 0.7545 & 20.916 \\
BudCache $(B=9)$ & \cmark & 9 & 536.22 & 3.36 & 5.26$\times$ & 0.3312 & 0.7371 & 19.086 \\
ERTACache$^\dagger$ $(B=9)$ & \cmark & 9 & 536.22 & 3.35 & 5.27$\times$ & 0.3399 & 0.7495 & \underline{21.283} \\
\rowcolor{tablelightblue}
\textbf{PRICE $(B=9)$} & \xmark & 9 & 536.23 & 3.37 & 5.24$\times$ &
\textbf{0.2869} & \textbf{0.7619} & \textbf{21.429} \\

\midrule
\emph{Vanilla 15 steps} & \xmark & 15 & 892.80 & 5.38 & 3.28$\times$ & 0.4078 & 0.6784 & 15.825 \\
TeaCache $(\delta=0.60)$ & \xmark & 15 & 893.27 & 5.43 & 3.25$\times$ & 0.3249 & 0.7341 & 17.798 \\
TaylorSeer $(S=5)$ & \xmark & 15 & 893.77 & 6.64 & 2.66$\times$ & 0.1672 & 0.8460 & 23.298 \\
SeaCache $(\delta=0.49)$ & \xmark & 15 & 893.63 & 5.46 & 3.23$\times$ & \underline{0.1614} & 0.8502 & 23.440 \\
MagCache $(K=5,\delta=0.16)$ & \xmark & 15 & 893.26 & 5.41 & 3.26$\times$ & 0.1828 & 0.8348 & 22.491 \\
SenCache $(\delta=609)$ & \xmark & 15 & 889.10 & 5.41 & 3.26$\times$ & 0.1691 & \underline{0.8503} & \underline{25.035} \\
BudCache $(B=15)$ & \cmark & 15 & 893.26 & 5.42 & 3.26$\times$ & 0.1712 & 0.8457 & 24.613 \\
ERTACache$^\dagger$ $(B=15)$ & \cmark & 15 & 893.26 & 5.42 & 3.26$\times$ & 0.1926 & 0.8286 & 24.746 \\
\rowcolor{tablelightblue}
\textbf{PRICE $(B=15)$} & \xmark & 15 & 893.27 & 5.47 & 3.23$\times$ &
\textbf{0.1604} & \textbf{0.8526} & \textbf{25.089} \\

\midrule
\emph{Vanilla 21 steps} & \xmark & 21 & 1249.92 & 7.58 & 2.33$\times$ & 0.3298 & 0.7296 & 17.298 \\
TeaCache $(\delta=0.38)$ & \xmark & 21 & 1250.31 & 7.68 & 2.30$\times$ & 0.2746 & 0.7676 & 18.827 \\
TaylorSeer $(S=3)$ & \xmark & 21 & 1250.74 & 8.79 & 2.01$\times$ & \underline{0.0794} & 0.9134 & 27.042 \\
SeaCache $(\delta=0.29)$ & \xmark & 21 & 1250.38 & 7.85 & 2.25$\times$ & 0.0802 & 0.9157 & 28.003 \\
MagCache $(K=5,\delta=0.05)$ & \xmark & 21 & 1250.30 & 7.83 & 2.26$\times$ & 0.1047 & 0.8964 & 25.951 \\
SenCache $(\delta=256)$ & \xmark & 21 & 1250.60 & 7.86 & 2.25$\times$ & 0.0827 & \underline{0.9168} & 28.268 \\
BudCache $(B=21)$ & \cmark & 21 & 1250.30 & 7.87 & 2.24$\times$ & 0.0828 & 0.9152 & \underline{28.497} \\
ERTACache$^\dagger$ $(B=21)$ & \cmark & 21 & 1250.30 & 7.84 & 2.25$\times$ & 0.1151 & 0.8857 & 28.444 \\
\rowcolor{tablelightblue}
\textbf{PRICE $(B=21)$} & \xmark & 21 & 1250.31 & 7.82 & 2.26$\times$ &
\textbf{0.0788} & \textbf{0.9172} & \textbf{28.513} \\

\tabledoublerule
\multicolumn{9}{c}{\rule{0pt}{2.7ex}\textbf{Qwen-Image} $1024{\times}1024$} \\[0.25ex]
\midrule
\textbf{Original: 50 steps} & \xmark & 50 & 6833.21 & 30.04 & 1.00$\times$ & -- & -- & -- \\

\midrule
\emph{Vanilla 7 steps} & \xmark & 7 & 956.65 & 4.31 & 6.97$\times$ & 0.5377 & \underline{0.5735} & 13.104 \\
TeaCache $(\delta=1.02)$ & \xmark & 7 & 956.99 & 4.38 & 6.86$\times$ & 0.5515 & 0.5583 & 13.060 \\
TaylorSeer $(S=12)$ & \xmark & 7 & 956.98 & 4.37 & 6.88$\times$ & 0.7514 & 0.4623 & 9.869 \\
ERTACache $(B=7)$ & \cmark & 7 & 956.98 & 4.37 & 6.88$\times$ & \underline{0.5324} & 0.5642 & \underline{13.332} \\
\rowcolor{tablelightblue}
\textbf{PRICE $(B=7)$} & \xmark & 7 & 956.98 & 4.37 & 6.87$\times$ &
\textbf{0.3877} & \textbf{0.6491} & \textbf{16.941} \\

\midrule
\emph{Vanilla 13 steps} & \xmark & 13 & 1776.63 & 7.89 & 3.81$\times$ & 0.4125 & 0.6495 & 14.438 \\
TeaCache $(\delta=0.51)$ & \xmark & 13 & 1776.93 & 7.96 & 3.78$\times$ & \underline{0.2867} & \underline{0.7410} & \underline{17.391} \\
TaylorSeer $(S=5)$ & \xmark & 13 & 1776.92 & 7.94 & 3.78$\times$ & 0.4462 & 0.6474 & 14.083 \\
ERTACache $(B=13)$ & \cmark & 13 & 1776.92 & 7.95 & 3.78$\times$ & 0.3068 & 0.7084 & 16.499 \\
\rowcolor{tablelightblue}
\textbf{PRICE $(B=13)$} & \xmark & 13 & 1776.92 & 7.95 & 3.78$\times$ &
\textbf{0.2360} & \textbf{0.7659} & \textbf{22.910} \\
\bottomrule
\end{tabular}%
}
\end{table*}

\subsection{Text-to-Image Generation}
Table~\ref{tab:reconstruct} shows that \methodname{} achieves state-of-the-art
reconstruction fidelity on FLUX.1-dev and Qwen-Image under matched mean NFE,
leading LPIPS, SSIM, and PSNR across all reported budgets.
On FLUX, at $B=9$, it delivers $5.24\times$ acceleration and improves over
SenCache from $0.2939$ to $0.2869$ in LPIPS and from $20.916$ to $21.429$~dB
in PSNR at the same reported latency of $3.37$~s. These gains persist at
$B=15$ and $B=21$, where \methodname{} also leads all three metrics.
On Qwen-Image at $B=7$ ($6.87\times$ acceleration), the strongest of the
additional baselines in Appendix~\ref{app:more-comparisons}
(Table~\ref{tab:qwen-b7}) is SenCache: \methodname{} is better in LPIPS
($0.3877$ vs.\ $0.3911$) and PSNR ($+0.42$~dB), and SenCache is better in SSIM.
At $B=13$, it further reaches $0.2360$ LPIPS and $22.910$~dB PSNR,
compared with $0.2867$ and $17.391$ for TeaCache, the strongest reconstruction
baseline at this budget (for additional experimental details and results,
see Appendix~\ref{app:additional-results}).

\begin{figure*}[!t]
\centering
\setlength{\abovecaptionskip}{2pt}
\setlength{\belowcaptionskip}{0pt}
\includegraphics[width=\linewidth]{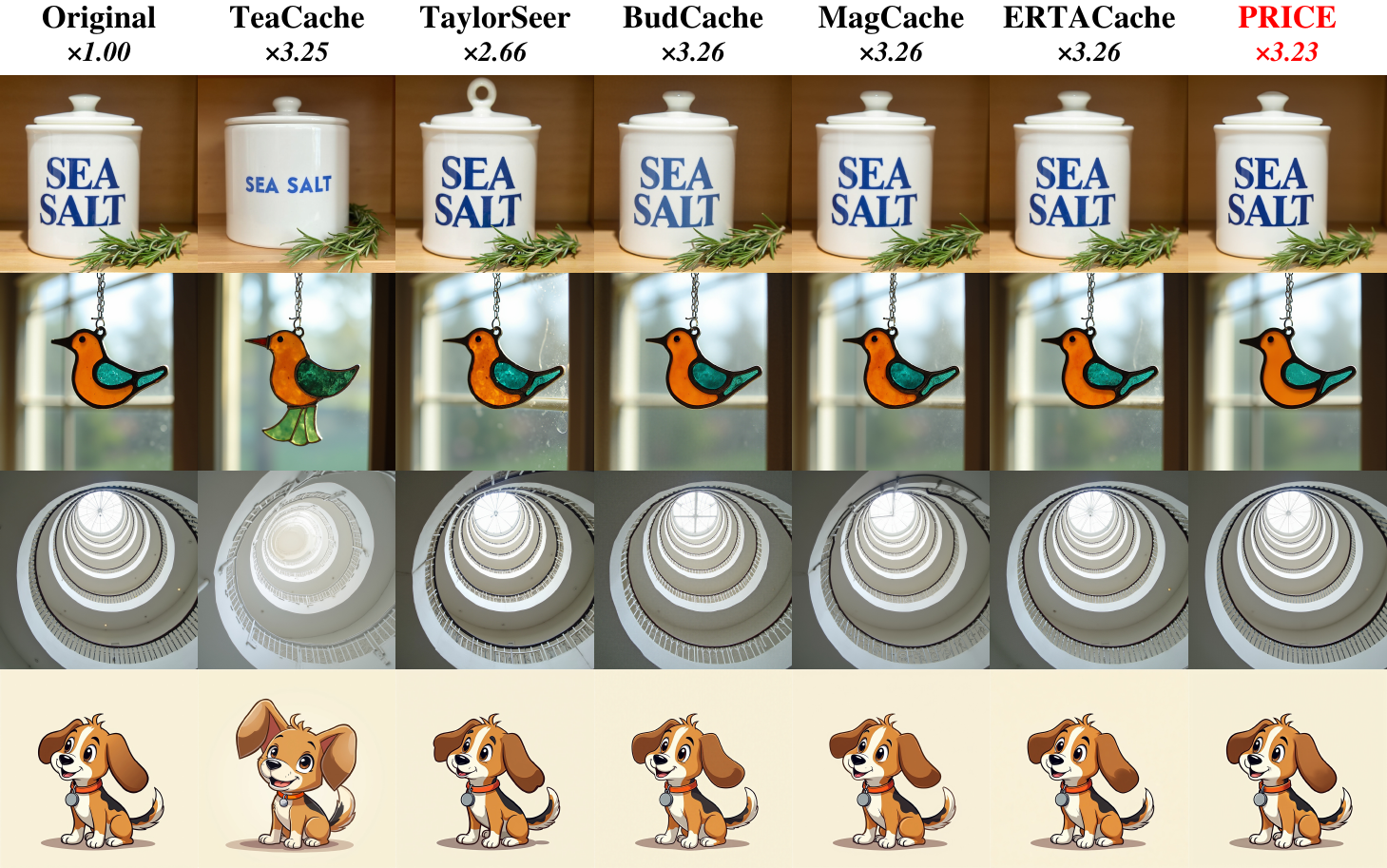}
\vspace{0pt}
\caption{Visual comparison of $3.2\times$ accelerated \textbf{FLUX.1-dev}.}
\label{fig:flux-compare}
\par\vspace{6pt}
\begingroup
    \centering
    \setlength{\belowcaptionskip}{5pt}
    \captionof{table}{
        Ablations and analyses on \textbf{FLUX.1-dev} at $B=9$:
        \textbf{(a)} components of $R_i=S_i\lvert h_i\rvert w_i$;
        \textbf{(b)} suffix-adaptive (\textit{w/}) versus fixed global
        (\textit{w/o}) thresholds, both with exactly $B$ full evaluations;
        \textbf{(c)}--\textbf{(e)} further ablations; \textbf{(f)} rank
        correlation of a score with the error caused by caching one step.
    }
    \label{tab:ri_ablation}
    \scriptsize
    \setlength{\tabcolsep}{3.0pt}
    \renewcommand{\arraystretch}{1.02}
    \begin{minipage}[t]{0.545\linewidth}
        \vspace{0pt}
        \begin{tabularx}{\linewidth}[t]{@{}l X ccc@{}}
            \toprule
            \textbf{Choices}
            & \textbf{Variant}
            & \textbf{LPIPS} $\downarrow$
            & \textbf{SSIM} $\uparrow$
            & \textbf{PSNR} $\uparrow$ \\
            \midrule
            \multicolumn{5}{@{}l}{\textbf{(a)} Risk score $R_i$} \\
            \rowcolor{black!12}
            \textbf{PRICE}
            & $\boldsymbol{S_i\lvert h_i\rvert w_i}$
            & \textbf{0.2869} & \textbf{0.7619} & \textbf{21.429} \\
            \textit{w/o} propagation
            & $S_i\lvert h_i\rvert$
            & 0.3655 & 0.7248 & 18.277 \\
            \textit{w/o} local
            & $\lvert h_i\rvert w_i$
            & 0.5282 & 0.6700 & 18.823 \\
            \textit{w/o} injection
            & $S_iw_i$
            & 0.3508 & 0.7265 & 20.011 \\
            \midrule
            \multicolumn{5}{@{}l}{\textbf{(b)} Dynamic threshold} \\
            \rowcolor{black!12}
            \textbf{\textit{w/}}
            & $\boldsymbol{\tau_i=F_i^{-1}(m_i/n_i)}$
            & \textbf{0.2869} & \textbf{0.7619} & \textbf{21.429} \\
            \textit{w/o}
            & $\tau=F^{-1}(m/n)$
            & 0.3928 & 0.7144 & 19.359 \\
            \bottomrule
        \end{tabularx}

        \vspace{5pt}
        \begin{tabularx}{\linewidth}[t]{@{}X ccccc@{}}
            \toprule
            \textbf{(f)} Spearman $\rho$ with
            & \textbf{Local}
            & \textbf{Latent}
            & \textbf{LPIPS}
            & $\boldsymbol{1{-}}$\textbf{SSIM}
            & \textbf{MSE} \\
            \midrule
            Local term $S_i$
            & \textbf{0.851} & 0.284 & 0.343 & 0.370 & 0.293 \\
            \rowcolor{black!12}
            \textbf{PRICE} $\boldsymbol{R_i}$
            & 0.812 & \textbf{0.610} & \textbf{0.664} & \textbf{0.686} & \textbf{0.616} \\
            \bottomrule
        \end{tabularx}
    \end{minipage}%
    \hfill
    \begin{minipage}[t]{0.425\linewidth}
        \vspace{0pt}
        \renewcommand{\arraystretch}{1.277}
        \begin{tabularx}{\linewidth}[t]{@{}X ccc@{}}
            \toprule
            \textbf{Choices}
            & \textbf{LPIPS} $\downarrow$
            & \textbf{SSIM} $\uparrow$
            & \textbf{PSNR} $\uparrow$ \\
            \midrule
            \multicolumn{4}{@{}l}{\textbf{(c)} Full-step schedule (identical residual reuse)} \\
            Random
            & 0.5187 & 0.6196 & 15.24 \\
            Uniform
            & 0.3747 & 0.7100 & 17.60 \\
            \rowcolor{black!12}
            \textbf{PRICE}
            & \textbf{0.2869} & \textbf{0.7619} & \textbf{21.43} \\
            \midrule
            \multicolumn{4}{@{}l}{\textbf{(d)} Schedule used to collect the risk bank} \\
            Random
            & 0.3071 & 0.7204 & 20.56 \\
            \rowcolor{black!12}
            \textbf{Uniform (PRICE)}
            & \textbf{0.2869} & \textbf{0.7619} & \textbf{21.43} \\
            \midrule
            \multicolumn{4}{@{}l}{\textbf{(e)} Sensitivity estimate $L_j$} \\
            Fixed-time secant
            & 0.2994 & 0.7581 & 20.98 \\
            \rowcolor{black!12}
            \textbf{Adjacent (PRICE)}
            & \textbf{0.2869} & \textbf{0.7619} & \textbf{21.43} \\
            \bottomrule
        \end{tabularx}
    \end{minipage}

\endgroup
\end{figure*}

Table~\ref{tab:generation_quality} evaluates reference-free quality.
On Qwen-Image at $B=7$, \methodname{} leads all four reported metrics among
the compared accelerated methods, increasing CycleReward from ERTACache's
$1.1147$ to $1.3723$. It also leads both CLIP variants at $B=13$.
On FLUX at $B=21$, it achieves the best CycleReward, CLIP-B, and CLIP-L,
while HPS~v2.1 remains competitive.
Figure~\ref{fig:flux-compare} compares outputs at approximately $3.2\times$
acceleration. Relative to the displayed baselines, \methodname{} better
preserves reference lettering, circular contours, and character appearance,
consistent with its reconstruction scores.

\subsection{Text-to-Video Generation}
Table~\ref{tab:wan_video} extends the comparison to Wan2.1.
At $B=13$, \methodname{} achieves $3.49\times$ acceleration with the best
LPIPS ($0.2180$), SSIM ($0.7338$), and PSNR ($21.119$) among the compared
methods. At $B=21$, it again leads all three metrics, improving PSNR by
$0.48$~dB over ERTACache at a comparable latency of approximately $108$~s.
Its VBench score at this budget is $85.02\%$, within $0.28$ percentage points
of the best accelerated method. At $B=13$, however, its VBench score is
$81.98\%$, below SeaCache's $84.19\%$, indicating that stronger reconstruction
does not uniformly translate into higher reference-free video quality.
Figure~\ref{fig:wan-nfe21-visualization} shows that \methodname{} preserves
content and fine details closer to full computation across the displayed frames.

\begin{table*}[t]
\centering
\setlength{\parskip}{0pt}
\setlength{\abovecaptionskip}{3pt}
\setlength{\belowcaptionskip}{0pt}
\caption{Results on \textbf{Wan2.1}. Blue: PRICE; best: bold; second best: underlined.}
\label{tab:wan_video}

\setlength{\tabcolsep}{3.5pt}
\renewcommand{\arraystretch}{0.94}
\resizebox{\linewidth}{!}{%
\begin{tabular}{@{}
l|
>{\centering\arraybackslash}m{1.34cm}|
>{\centering\arraybackslash}m{1.34cm}|
>{\centering\arraybackslash}m{1.34cm}
>{\centering\arraybackslash}m{1.34cm}|
>{\centering\arraybackslash}m{1.34cm}
>{\centering\arraybackslash}m{1.34cm}
>{\centering\arraybackslash}m{1.34cm}|
>{\centering\arraybackslash}m{1.34cm}
@{}}
\toprule
\multirow{2}{*}{\textbf{Method}} &
\multirow{2}{*}{\shortstack{\textbf{Extra}\\\textbf{Search}}} &
\multirow{2}{*}{\shortstack{\textbf{Mean}\\\textbf{NFE}}} &
\multicolumn{2}{c|}{\textbf{Acceleration}} &
\multicolumn{3}{c|}{\textbf{Reconstruction Quality}} &
\multirow{2}{*}{\textbf{VBench} $\uparrow$} \\
\cmidrule(lr){4-5}\cmidrule(lr){6-8}
&&& \makebox[1.34cm][c]{\resizebox{1.30cm}{!}{\textbf{Latency(s)}$\downarrow$}} & \textbf{Speed} $\uparrow$ &
\textbf{LPIPS} $\downarrow$ & \textbf{SSIM} $\uparrow$ & \textbf{PSNR} $\uparrow$ & \\
\midrule
\textbf{Original: 50 steps} & \xmark & 50 & 244.41 & 1.00$\times$ & -- & -- & -- & 85.41\% \\

\midrule
\emph{Vanilla 13 steps} & \xmark & 13 & 68.59 & 3.56$\times$ & 0.5271 & 0.4986 & 12.504 & 83.77\% \\
SeaCache $(\delta=0.53)$ & \xmark & 13 & 69.91 & 3.49$\times$ & 0.2268 & \underline{0.7233} & 19.078 & \textbf{84.19\%} \\
MagCache $(K=5,\delta=0.19)$ & \xmark & 13 & 69.82 & 3.50$\times$ & 0.2769 & 0.6826 & 17.531 & \underline{83.97\%} \\
BudCache $(B=13)$ & \cmark & 13 & 69.79 & 3.50$\times$ & 0.2273 & 0.7178 & 20.259 & 81.87\% \\
TeaCache $(\delta=0.25)$ & \xmark & 13 & 69.87 & 3.49$\times$ & 0.2999 & 0.6658 & 16.980 & 83.41\% \\
ERTACache $(B=13)$ & \cmark & 13 & 69.89 & 3.49$\times$ & \underline{0.2215} & 0.7150 & \underline{20.741} & 81.42\% \\
\rowcolor{tablelightblue}
\textbf{PRICE $(B=13)$} & \xmark & 13 & 69.86 & 3.49$\times$ & \textbf{0.2180} &
\textbf{0.7338} & \textbf{21.119} & 81.98\% \\

\midrule
\emph{Vanilla 21 steps} & \xmark & 21 & 106.56 & 2.29$\times$ & 0.4604 & 0.5388 & 13.325 & 84.20\% \\
SeaCache $(\delta=0.25)$ & \xmark & 21 & 107.54 & 2.27$\times$ & \underline{0.0912} & \underline{0.8632} & 24.419 & \textbf{85.30\%} \\
MagCache $(K=5,\delta=0.13)$ & \xmark & 21 & 107.62 & 2.27$\times$ & 0.1079 & 0.8390 & 22.973 & 85.27\% \\
BudCache $(B=21)$ & \cmark & 21 & 107.60 & 2.27$\times$ & 0.0967 & 0.8579 & 24.672 & \underline{85.28\%} \\
TeaCache $(\delta=0.13)$ & \xmark & 21 & 107.56 & 2.27$\times$ & 0.1713 & 0.7677 & 20.001 & 84.85\% \\
ERTACache $(B=21)$ & \cmark & 21 & 107.66 & 2.27$\times$ & 0.1039 & 0.8454 & \underline{25.079} & 84.93\% \\
\rowcolor{tablelightblue}
\textbf{PRICE $(B=21)$} & \xmark & 21 & 107.54 & 2.27$\times$ & \textbf{0.0910} &
\textbf{0.8653} & \textbf{25.559} & 85.02\% \\
\bottomrule
\end{tabular}%
}

\vspace{4pt}
\includegraphics[width=\linewidth]{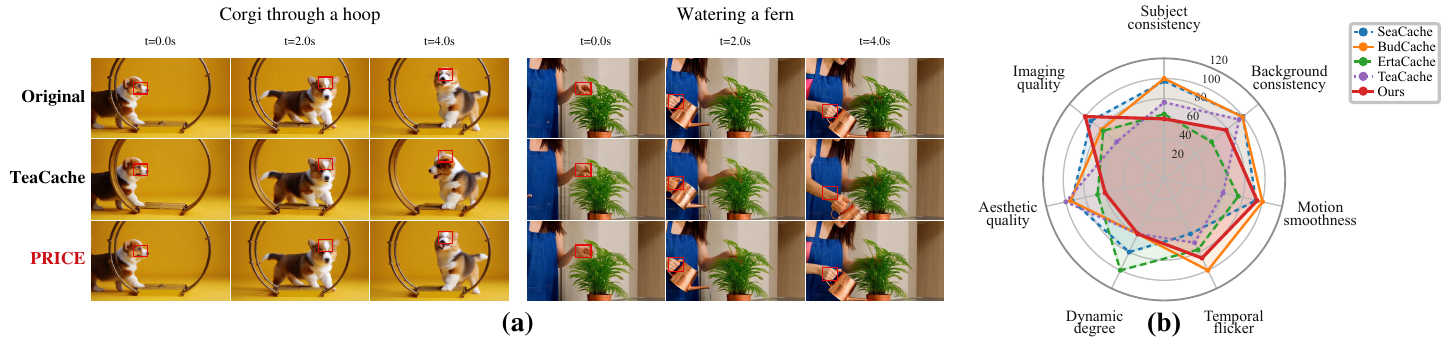}
\captionof{figure}{Qualitative and VBench comparison on \textbf{Wan2.1} at
$B=21$. The left panel compares representative video frames, and the right
panel summarizes normalized VBench dimensions.}
\label{fig:wan-nfe21-visualization}
\vspace{0pt}
\end{table*}

\subsection{Ablation Study}
\label{sec:ablation}

\paragraph{Risk-score components.}
Table~\ref{tab:ri_ablation}(a) isolates the factors in
$R_i=S_i\lvert h_i\rvert w_i$ at $B=9$.
Removing local discrepancy $S_i$ causes the largest LPIPS degradation,
from $0.2869$ to $0.5282$, showing the importance of adapting decisions to
the current sample. Removing downstream propagation $w_i$ or injection
scaling $\lvert h_i\rvert$ increases LPIPS to $0.3655$ or $0.3508$,
respectively. The complete score leads all three metrics, supporting the
joint use of sample-dependent discrepancy and trajectory-dependent scaling.

\paragraph{Dynamic threshold allocation.}
Table~\ref{tab:ri_ablation}(b) replaces the suffix-adaptive threshold with
a single global threshold $\tau=\widehat F^{-1}(m/n)$, computed once from the
complete risk bank (Section~\ref{sec:price-dynamic-caching}). Both variants
apply the same feasibility rules and therefore use exactly $B$ full
evaluations. At $B=9$, adapting
the threshold reduces LPIPS from $0.3928$ to $0.2869$ ($27.0\%$),
while increasing SSIM from $0.7144$ to $0.7619$ and PSNR from $19.359$ to
$21.429$~dB. This improvement at matched computation supports conditioning
allocation on the remaining trajectory: the suffix quantile updates the
required reuse fraction and the reference opportunities still available.
Gains persist at $B=15$ and $B=21$, with LPIPS reductions of $11.5\%$
and $11.8\%$, respectively (Appendix~\ref{app:additional-ablation-results}).

\paragraph{Schedule under identical residual reuse.}
Table~\ref{tab:ri_ablation}(c) fixes the caching mechanism (the residual
reuse of Eq.~(\ref{eq:price-residual})) and the budget (exactly $B=9$ full
evaluations) and changes only which steps are computed. A uniform schedule
gives $0.3747$ LPIPS and a random one $0.5187$, against $0.2869$ for
\methodname{}: the gain comes from the schedule, not from the reuse mechanism.

\paragraph{Risk-bank collection schedule.}
Table~\ref{tab:ri_ablation}(d) collects the risk bank under a random schedule
with the same number of full evaluations. PSNR drops from $21.43$ to
$20.56$~dB, still far above a uniform schedule without \methodname{}
($17.60$~dB). Irregular gaps between full evaluations make the stored risks
a less accurate reference, so we recommend the uniform schedule
(Appendix~\ref{app:bank-mismatch}).

\subsection{Discussion}
\label{sec:discussion}

\paragraph{Does the risk score rank terminal errors?}
We use the single-step intervention of
Figure~\ref{fig:local-vs-terminal-error}: we cache a single position
$i\in\{2,\ldots,48\}$ of a 50-step FLUX.1-dev trajectory and compute all
other steps, for all 47 positions on 32 DrawBench prompts, and average the
per-prompt Spearman correlation between a score and each measured error.
In Table~\ref{tab:ri_ablation}(f), $R_i$ ranks positions by their terminal
error with $\rho$ between $0.61$ and $0.69$ (pairwise accuracy $75.5\%$ to
$79.1\%$). The local term $S_i$ tracks the local error slightly better
($0.85$ vs.\ $0.81$) but predicts the terminal error poorly ($\rho$ from
$0.28$ to $0.37$): the step-size and propagation factors are what make the
score predictive, though imperfectly.

\paragraph{Is the adjacent secant an adequate estimate?}
Eq.~(\ref{eq:price-offline-sensitivity}) compares adjacent timesteps, so
$L_j$ also contains the time dependence of $v_\theta$: it is a
trajectory-sensitivity proxy, not the fixed-time Lipschitz constant of the
bound. Table~\ref{tab:ri_ablation}(e) replaces it throughout the method with
a fixed-time secant,
$L_j^{\mathrm{state}}=\|v_\theta(\mathbf x_j,t_j)-v_\theta(\mathbf x_{j-1},t_j)\|_2
/\|\mathbf x_j-\mathbf x_{j-1}\|_2$. Fidelity is slightly lower ($20.98$
vs.\ $21.43$~dB PSNR), so \methodname{} does not rely on the mixed estimate,
and we keep the adjacent secant, which needs no extra forward passes.

\section{Conclusion}
\label{sec:conclusion}

We presented \methodname{}, a training-free method for diffusion caching
under exact compute budgets. Starting from the observation that similar
local errors can have different final effects, we derived a propagation-based
risk score combining local discrepancy, solver scaling, and downstream
sensitivity. A suffix-quantile controller uses this score to allocate reuse
according to the remaining opportunities and quota, while feasibility rules
ensure the requested number of full evaluations. Experiments on FLUX.1-dev,
Qwen-Image, and Wan2.1 show improved reconstruction fidelity over the
compared caching methods at matched budgets, with speedups of $5.24\times$, $6.87\times$, and
$3.49\times$, respectively. The ablations support combining terminal-risk estimation with
adaptive allocation. Future work could extend this perspective to layer-wise caching
and adaptive timestep selection, and investigate whether calibration statistics
can be shared across budgets or sampling grids.

\section*{Reproducibility Statement}

Section~\ref{sec:method} and Appendix~\ref{app:algorithms}
(Algorithms~\ref{alg:price-offline} and~\ref{alg:price-online}) specify
the offline calibration and online inference procedures of \methodname{}.
The assumptions and complete proof of Proposition~\ref{thm:price-terminal-bound}
are given in Appendix~\ref{app:proof-terminal-bound}, and further theoretical
results are given in Appendix~\ref{app:additional-theory}.
Section~\ref{sec:experiments} and Appendix~\ref{app:experimental-settings}
describe the evaluation setup: the metrics (Appendix~\ref{app:metrics}), the
model, budget, and calibration configurations
(Appendix~\ref{app:model-configuration}), the official codebases and frozen
hyperparameters of all baselines (Appendix~\ref{app:baseline-settings}),
and the hardware and time cost (Appendix~\ref{app:hardware-time-cost}).
The prompt-selection protocol for the video benchmark is described in
Appendix~\ref{app:wan-more-qualitative}.

{
  \small
  \bibliographystyle{agilab}
  \bibliography{reference}
}

\appendix

\newpage
\appendix
\begingroup
\label{app:roadmap}
\addcontentsline{toc}{section}{Appendix}
\definecolor{apptocblue}{RGB}{45,86,130}
\newcommand{\apptocdots}{\leaders\hbox to 0.62em{\hss.\hss}\hfill}
\newcommand{\apptocmain}[3]{%
    \par\noindent\hspace*{3.4em}%
    \makebox[2.0em][l]{\textcolor{apptocblue}{\bfseries #1}}%
    \textcolor{apptocblue}{\bfseries\hyperref[#3]{#2}}%
    \hfill{\bfseries\pageref*{#3}}\par\vspace{0.12em}}
\newcommand{\apptocsub}[3]{%
    \par\noindent\hspace*{5.4em}%
    \makebox[3.1em][l]{\textcolor{apptocblue}{#1}}%
    \textcolor{apptocblue}{\hyperref[#3]{#2}}%
    \apptocdots\pageref*{#3}\par\vspace{0.18em}}

\vspace*{0.2in}
{\Huge\bfseries Appendix\par}
\vspace{0.95in}
{\LARGE\bfseries Table of Contents\par}
\vspace{0.12in}
\hrule
\vspace{0.16in}
{\large
    \apptocmain{A}{Complete Algorithms}{app:algorithms}
    \apptocsub{A.1}{Offline Calibration}{app:offline-algorithm}
    \apptocsub{A.2}{Online PRICE Inference}{app:online-algorithm}
    \apptocmain{B}{Theoretical Analysis}{app:theoretical-analysis}
    \apptocsub{B.1}{Proof of Proposition 3.1}{app:proof-terminal-bound}
    \apptocsub{B.2}{Additional Theoretical Results}{app:additional-theory}
    \apptocmain{C}{Experimental Settings}{app:experimental-settings}
    \apptocsub{C.1}{Metrics}{app:metrics}
    \apptocsub{C.2}{Model Configuration}{app:model-configuration}
    \apptocsub{C.3}{Baseline Settings}{app:baseline-settings}
    \apptocsub{C.4}{Hardware and Time Cost}{app:hardware-time-cost}
    \apptocmain{D}{Additional Experimental Results}{app:additional-results}
    \apptocsub{D.1}{More Qualitative Results on Wan2.1}{app:wan-more-qualitative}
    \apptocsub{D.2}{Additional Ablation Results}{app:additional-ablation-results}
    \apptocsub{D.3}{Analysis of the Risk Score and the Controller}{app:risk-controller-analysis}
    \apptocsub{D.4}{Additional Quantitative Comparisons}{app:more-comparisons}
    \apptocsub{D.5}{Relation to TeaCache}{app:teacache-relation}
    \apptocmain{E}{Additional Qualitative Results}{app:additional-qualitative-results}
    \apptocsub{E.1}{FLUX.1-dev}{app:more-visuals-flux}
    \apptocsub{E.2}{Wan2.1}{app:more-visuals-wan}
    \apptocsub{E.3}{Qwen-Image}{app:more-visuals-qwen}
}
\endgroup
\clearpage

\section{Complete Algorithms}
\label{app:algorithms}

\subsection{Offline Calibration}
\label{app:offline-algorithm}

Algorithm~\ref{alg:price-offline} prepares the references used for online
allocation: a model--scheduler propagation table for estimating terminal risk,
and a budget-specific risk bank for comparing remaining reuse opportunities.
Each eligible score is recorded before the prescribed action, matching the
information order at inference. The resulting artifacts are frozen, while the
inference allocation remains sample-dependent. We write
$\mathcal B_{1:D}(\cdot,t_i,\mathbf c)$ for sequentially applying all $D$
blocks from Section~\ref{sec:method-preliminaries}. Both calibration and
inference retain the input embedding and output head at every step.

\begin{algorithm}[H]
\caption{PRICE offline calibration}
\label{alg:price-offline}
\begin{algorithmic}[1]
\Require Pretrained denoiser, solver grid $\{t_i\}_{i=0}^{T}$, calibration set $\mathcal C$, budgets $\mathcal B$, forced-full set $\mathcal F$
\Ensure Propagation table $\{|h_i|,L_i,w_i\}$ and banks $\{\mathbf R^{(B)}\}_{B\in\mathcal B}$
\State $\mathcal E\gets\{0,\ldots,T-1\}\setminus\mathcal F$
\For{each calibration prompt $k\in\mathcal C$}
    \State Run an uncached trajectory and store $\{\mathbf x_i^{(k)},\mathbf v_i^{(k)}\}_{i=0}^{T-1}$
    \State Store the adjacent secant at each timestep
\EndFor
\State Compute local sensitivity $L_i$ across $\mathcal C$ using Eq.~(\ref{eq:price-offline-sensitivity})
\State Set $w_{T-1}\gets1$
\For{$i=T-2,\ldots,0$}
    \State $w_i\gets(1+|h_{i+1}|L_{i+1})w_{i+1}$
\EndFor
\For{each target full-computation budget $B\in\mathcal B$}
    \State $M\gets T-B$; construct a uniform schedule with exactly $M$ cache actions in $\mathcal E$
    \For{each calibration prompt $k\in\mathcal C$}
        \State Initialize the hidden-state residual $\mathbf r_q$ and full anchor $(q,\mathbf x_q)$ as empty
        \For{$i=0,\ldots,T-1$}
            \If{a full anchor is available}
                \State Compute $d_i\gets\|\mathbf x_i-\mathbf x_q\|_2$ and $S_i$ using Eq.~(\ref{eq:price-local-proxy})
                \State Compute $R_i\gets S_i|h_i|w_i$ using Eq.~(\ref{eq:price-terminal-risk})
                \If{$i\in\mathcal E$}
                    \State Store $R_{k,i}^{(B)}\gets R_i$
                \EndIf
            \EndIf
            \State $\mathbf y_i^0\gets\mathcal P_\theta(\mathbf x_i,t_i,\mathbf c)$
            \If{the uniform schedule prescribes \fullact{}}
                \State $\mathbf y_i^D\gets\mathcal B_{1:D}(\mathbf y_i^0,t_i,\mathbf c)$; $\widetilde{\mathbf y}_i^D\gets\mathbf y_i^D$
                \State $(q,\mathbf x_q,\mathbf r_q)\gets(i,\mathbf x_i,\mathbf y_i^D-\mathbf y_i^0)$
            \Else
                \State $\widetilde{\mathbf y}_i^D\gets\mathbf y_i^0+\mathbf r_q$ \Comment{Skip the DiT stack}
            \EndIf
            \State $\widetilde{\mathbf v}_i\gets\mathcal O_\theta(\widetilde{\mathbf y}_i^D,t_i,\mathbf c)$
            \State Advance the chosen solver using $\widetilde{\mathbf v}_i$
        \EndFor
    \EndFor
\EndFor
\State \Return $\{|h_i|,L_i,w_i\}$ and $\{\mathbf R^{(B)}\}_{B\in\mathcal B}$
\end{algorithmic}
\end{algorithm}

\subsection{Online PRICE Inference}
\label{app:online-algorithm}

Algorithm~\ref{alg:price-online} converts the current terminal-risk estimate
and remaining quota into a full-computation or reuse action. Both scoring and
selection precede the expensive DiT stack, so a reuse decision never requires
the unavailable full output. Updating the anchors and remaining quota after
each action closes the allocation loop. The hidden-state operations are shown
for one conditioning branch.

\begin{algorithm}[H]
\caption{PRICE exact-budget inference}
\label{alg:price-online}
\begin{algorithmic}[1]
\Require Pretrained denoiser, $T$, full budget $B$, forced-full set $\mathcal F$, propagation table $\{|h_i|,L_i,w_i\}$, frozen bank $\mathbf R^{(B)}$
\Ensure Generated sample using exactly $B$ full evaluations
\State $\mathcal E\gets\{0,\ldots,T-1\}\setminus\mathcal F$; $M\gets T-B$
\State $m\gets M$; $n\gets|\mathcal E|$; initialize $\mathbf r_q$ and $(q,\mathbf x_q)$ as empty
\For{$i=0,\ldots,T-1$}
    \State Form $\mathbf x_i$ and compute $\mathbf y_i^0\gets\mathcal P_\theta(\mathbf x_i,t_i,\mathbf c)$
    \If{a full anchor $q$ exists}
        \State $d_i\gets\|\mathbf x_i-\mathbf x_q\|_2$
        \State $S_i\gets L_i d_i$; $R_i\gets S_i|h_i|w_i$
    \EndIf
    \If{$i\in\mathcal F$}
        \State $z_i\gets0$
    \ElsIf{$m=0$}
        \State $z_i\gets0$
    \ElsIf{$m=n$}
        \State $z_i\gets1$
    \Else
        \State $p_i\gets m/n$
        \State $\mathcal Y_i^{(B)}\gets\{R_{k,j}^{(B)}:k\in\mathcal C,\ j\in\mathcal E,\ j\ge i\}$
        \State $\tau_i\gets\operatorname{Quantile}(\mathcal Y_i^{(B)},p_i)$
        \State $z_i\gets\mathbb I[R_i\le\tau_i]$
    \EndIf
    \If{$z_i=0$}
        \State $\mathbf y_i^D\gets\mathcal B_{1:D}(\mathbf y_i^0,t_i,\mathbf c)$; $\widetilde{\mathbf y}_i^D\gets\mathbf y_i^D$
        \State $(q,\mathbf x_q,\mathbf r_q)\gets(i,\mathbf x_i,\mathbf y_i^D-\mathbf y_i^0)$
    \Else
        \State $\widetilde{\mathbf y}_i^D\gets\mathbf y_i^0+\mathbf r_q$ \Comment{Skip the DiT stack}
    \EndIf
    \State $\widetilde{\mathbf v}_i\gets\mathcal O_\theta(\widetilde{\mathbf y}_i^D,t_i,\mathbf c)$ \Comment{Evaluate the output head}
    \State Advance the chosen solver using $\widetilde{\mathbf v}_i$
    \If{$i\in\mathcal E$}
        \State $m\gets m-z_i$; $n\gets n-1$
    \EndIf
\EndFor
\State \textbf{assert} $\sum_i z_i=M$ and $\sum_i(1-z_i)=B$
\end{algorithmic}
\end{algorithm}

\section{Theoretical Analysis}
\label{app:theoretical-analysis}
\label{app:gronwall-proof}

\subsection{Proof of Proposition~\ref{thm:price-terminal-bound}}
\label{app:proof-terminal-bound}

\paragraph{Assumptions.}
\textbf{A1 (Local Lipschitz continuity of the full denoising field).}
For each timestep $t_i$ and condition $\mathbf c$,
\begin{equation}
    \left\|v_\theta(\mathbf x,t_i,\mathbf c)
    -v_\theta(\mathbf y,t_i,\mathbf c)\right\|_2
    \leq \Lambda_i\|\mathbf x-\mathbf y\|_2,
    \qquad
    \Lambda_i=\sup_{\mathbf x}
    \left\|J_{v_\theta}(\mathbf x,t_i,\mathbf c)\right\|_{\mathrm{op}} .
    \label{eq:gronwall-lipschitz-assumption}
\end{equation}
\textbf{A2 (Bounded cache perturbation).}
At the cached state, the output perturbation induced by the selected action satisfies
\begin{equation}
    \left\|\widetilde{\mathbf v}_i
    -v_\theta(\widetilde{\mathbf x}_i,t_i,\mathbf c)\right\|_2
    \leq z_iE_i .
    \label{eq:gronwall-cache-assumption}
\end{equation}
When $z_i=0$, the full output is evaluated and the perturbation is zero; when
$z_i=1$, $E_i$ bounds the velocity perturbation after the output head induced
by hidden-state residual reuse.

\paragraph{Paired trajectories and deviation.}
Let $\mathbf x_i^\star$ denote the full-computation discrete trajectory and
$\widetilde{\mathbf x}_i$ the cached trajectory.  They use the same timestep
grid and solver update,
\begin{equation}
    \widetilde{\mathbf x}_{i+1}
    =\widetilde{\mathbf x}_i+h_i\widetilde{\mathbf v}_i,
    \qquad
    \mathbf x_{i+1}^\star
    =\mathbf x_i^\star+h_i
    v_\theta(\mathbf x_i^\star,t_i,\mathbf c).
    \label{eq:gronwall-paired-updates}
\end{equation}
Define the per-step deviation
\begin{equation}
    \Delta_i:=\left\|\widetilde{\mathbf x}_i-\mathbf x_i^\star\right\|_2,
    \qquad \Delta_0=0 .
    \label{eq:gronwall-deviation}
\end{equation}

\begin{lemma}[One-step cache-error recursion]
\label{lem:cache-error-recursion}
Under A1 and A2,
\begin{equation}
    \Delta_{i+1}\leq
    \left(1+|h_i|\Lambda_i\right)\Delta_i
    {}+z_i|h_i|E_i .
    \label{eq:cache-error-recursion-app}
\end{equation}
\end{lemma}
\begin{proof}
Subtracting the two update rules gives
\begin{equation}
    \widetilde{\mathbf x}_{i+1}-\mathbf x_{i+1}^\star
    =
    \left(\widetilde{\mathbf x}_i-\mathbf x_i^\star\right)
    +h_i\left[
    \widetilde{\mathbf v}_i
    -v_\theta(\mathbf x_i^\star,t_i,\mathbf c)\right].
    \label{eq:gronwall-subtracted-updates}
\end{equation}
Insert and subtract
$v_\theta(\widetilde{\mathbf x}_i,t_i,\mathbf c)$ inside the bracket:
\begin{align}
    \widetilde{\mathbf x}_{i+1}-\mathbf x_{i+1}^\star
    ={}&\widetilde{\mathbf x}_i-\mathbf x_i^\star \notag\\
    &+h_i\left[
    \widetilde{\mathbf v}_i
    -v_\theta(\widetilde{\mathbf x}_i,t_i,\mathbf c)\right] \notag\\
    &+h_i\left[
    v_\theta(\widetilde{\mathbf x}_i,t_i,\mathbf c)
    -v_\theta(\mathbf x_i^\star,t_i,\mathbf c)\right].
    \label{eq:gronwall-add-subtract}
\end{align}
Taking norms and applying the triangle inequality,
\begin{align}
    \Delta_{i+1}
    \leq{}&\Delta_i+|h_i|\left\|
    \widetilde{\mathbf v}_i
    -v_\theta(\widetilde{\mathbf x}_i,t_i,\mathbf c)\right\|_2 \notag\\
    &+|h_i|\left\|
    v_\theta(\widetilde{\mathbf x}_i,t_i,\mathbf c)
    -v_\theta(\mathbf x_i^\star,t_i,\mathbf c)\right\|_2 .
    \label{eq:gronwall-triangle}
\end{align}
By A2, the second term is at most $z_i|h_i|E_i$; by A1, the
third term is at most $|h_i|\Lambda_i\Delta_i$.  Therefore,
\begin{align}
    \Delta_{i+1}
    &\leq \Delta_i+|h_i|\Lambda_i\Delta_i+z_i|h_i|E_i \notag\\
    &=\left(1+|h_i|\Lambda_i\right)\Delta_i+z_i|h_i|E_i ,
    \label{eq:gronwall-one-step-final}
\end{align}
which proves Lemma~\ref{lem:cache-error-recursion}.
\end{proof}

\paragraph{Upper Bound.}
We now prove Proposition~\ref{thm:price-terminal-bound} by induction.  Specifically,
for every $m\in\{0,1,\ldots,T\}$, we show
\begin{equation}
    \Delta_m\leq
    \sum_{i=0}^{m-1}z_i|h_i|E_i
    \prod_{j=i+1}^{m-1}\left(1+|h_j|\Lambda_j\right).
    \label{eq:discrete-gronwall-induction}
\end{equation}
The statement of Proposition~\ref{thm:price-terminal-bound} is the case $m=T$.

\textbf{Base case ($m=0$).}
The right-hand side is an empty sum and therefore equals zero, matching the
initial condition $\Delta_0=0$.

\textbf{Inductive step.}
Assume Eq.~(\ref{eq:discrete-gronwall-induction}) holds for some
$m\in\{0,\ldots,T-1\}$.  Applying Lemma~\ref{lem:cache-error-recursion} at
index $i=m$ gives
\begin{equation}
    \Delta_{m+1}\leq
    \left(1+|h_m|\Lambda_m\right)\Delta_m+z_m|h_m|E_m .
    \label{eq:gronwall-inductive-recursion}
\end{equation}
Substituting the inductive hypothesis for $\Delta_m$ yields
\begin{align}
    \Delta_{m+1}
    \leq{}&
    \left(1+|h_m|\Lambda_m\right)
    \sum_{i=0}^{m-1}z_i|h_i|E_i
    \prod_{j=i+1}^{m-1}\left(1+|h_j|\Lambda_j\right)
    \notag\\
    &+z_m|h_m|E_m .
    \label{eq:gronwall-substitute-induction}
\end{align}
Absorbing the factor $\left(1+|h_m|\Lambda_m\right)$ into each
product extends its upper index from $m-1$ to $m$:
\begin{equation}
    \Delta_{m+1}\leq
    \sum_{i=0}^{m-1}z_i|h_i|E_i
    \prod_{j=i+1}^{m}\left(1+|h_j|\Lambda_j\right)
    +z_m|h_m|E_m .
    \label{eq:gronwall-absorbed-factor}
\end{equation}
The trailing term $z_m|h_m|E_m$ corresponds to $i=m$, for which the product
from $j=m+1$ to $m$ is empty and equals one.  Hence, the two terms merge into
\begin{equation}
    \Delta_{m+1}\leq
    \sum_{i=0}^{m}z_i|h_i|E_i
    \prod_{j=i+1}^{m}\left(1+|h_j|\Lambda_j\right),
    \label{eq:gronwall-merged-sum}
\end{equation}
which is exactly Eq.~(\ref{eq:discrete-gronwall-induction}) with $m$ replaced
by $m+1$.  The induction is complete.  Setting $m=T$ yields
\begin{equation}
    \Delta_T\leq
    \sum_{i=0}^{T-1}z_i|h_i|E_i
    \prod_{j=i+1}^{T-1}\left(1+|h_j|\Lambda_j\right),
    \label{eq:gronwall-terminal-bound-app}
\end{equation}
which proves Proposition~\ref{thm:price-terminal-bound}.

\subsection{Additional Theoretical Results}
\label{app:additional-theory}

We extend Proposition~\ref{thm:price-terminal-bound} to bound error relative to a
continuous reference trajectory. In addition to propagating cache
perturbations across steps, the analysis accounts for velocity-field
approximation and numerical discretization errors. Removing these two error
sources recovers the recursion in Proposition~\ref{thm:price-terminal-bound}.

Let $\mathbf x(t)$ solve the reference ODE
\begin{equation}
    \frac{\mathrm d\mathbf x(t)}{\mathrm dt}
    =v^\star(\mathbf x(t),t,\mathbf c),
    \qquad h_i=t_{i+1}-t_i,
    \label{eq:continuous-reference-ode}
\end{equation}
and let $\widetilde{\mathbf x}_i$ follow the cached update in
Eq.~(\ref{eq:gronwall-paired-updates}).  In addition to A1 and A2, we make the
following assumptions.

\paragraph{Additional assumptions.}
\textbf{A3 (Bounded velocity-field approximation error).}
At each timestep $t_i$, the learned denoising field satisfies
\begin{equation}
    \left\|v_\theta(\mathbf x,t_i,\mathbf c)
    -v^\star(\mathbf x,t_i,\mathbf c)\right\|_2
    \leq \eta_i
    \label{eq:velocity-approximation-assumption}
\end{equation}
for all states encountered by the reference and cached trajectories.
\textbf{A4 (Bounded higher-order total derivatives along the reference
trajectory).}
For an arbitrary expansion order $n\geq2$ and the interval $I_i$ with
endpoints $t_i$ and $t_{i+1}$, suppose
\begin{equation}
    \sup_{t\in I_i}
    \left\|
    \frac{\mathrm d^k}{\mathrm dt^k}
    v^\star(\mathbf x(t),t,\mathbf c)
    \right\|_2
    \leq M_i^{(k)},
    \qquad k=1,\ldots,n-1 .
    \label{eq:reference-higher-derivative-assumption}
\end{equation}
Define the deviation from the continuous reference trajectory as
\begin{equation}
    \overline{\Delta}_i
    :=\left\|\widetilde{\mathbf x}_i-\mathbf x(t_i)\right\|_2,
    \qquad \overline{\Delta}_0=0 .
    \label{eq:continuous-reference-deviation}
\end{equation}

For compactness, define the order-$n$ local discretization bound
\begin{equation}
    \mathcal D_i^{(n)}
    :=\sum_{k=2}^{n}
    \frac{|h_i|^k}{k!}M_i^{(k-1)} .
    \label{eq:order-n-local-discretization}
\end{equation}

\begin{graytheorem}[Generalized terminal-error bound]
\label{thm:price-continuous-terminal-bound}
Under A1--A4, for any Taylor expansion order $n\geq2$, the terminal deviation
of a cached trajectory with an arbitrary set of cache actions satisfies
\begin{equation}
    \overline{\Delta}_T
    \leq
    \sum_{i=0}^{T-1}
    \left(
        z_i|h_i|E_i
        +|h_i|\eta_i
        +\mathcal D_i^{(n)}
    \right)
    \prod_{j=i+1}^{T-1}
    \left(1+|h_j|\Lambda_j\right).
    \label{eq:continuous-terminal-bound}
\end{equation}
Thus, cache approximation, velocity-field approximation, and all retained
orders of the local discretization error are propagated by the same downstream
sensitivity factors.  Setting $\eta_i=\mathcal D_i^{(n)}=0$ reduces the
recursion and its terminal bound to the cache-only result in
Proposition~\ref{thm:price-terminal-bound}.
\end{graytheorem}

\begin{proof}
Expanding the reference solution over $I_i$ to arbitrary order $n\geq2$ gives
\begin{align}
    \mathbf x(t_{i+1})
    ={}&\mathbf x(t_i)
    +h_i v^\star(\mathbf x(t_i),t_i,\mathbf c)
    +\boldsymbol\rho_i, \notag\\
    \boldsymbol\rho_i
    ={}&\sum_{k=2}^{n-1}\frac{h_i^k}{k!}
    \left.
    \frac{\mathrm d^{k-1}}{\mathrm dt^{k-1}}
    v^\star(\mathbf x(t),t,\mathbf c)
    \right|_{t=t_i}
    +\boldsymbol\rho_i^{(n)},
    \label{eq:reference-order-n-expansion}
\end{align}
where $\boldsymbol\rho_i$ denotes the local discretization remainder, distinct
from the cached hidden-state residual $\mathbf r_i$, and the sum is empty
for $n=2$. Taylor's theorem and A4 imply
\begin{equation}
    \left\|\boldsymbol\rho_i^{(n)}\right\|_2
    \leq\frac{|h_i|^n}{n!}M_i^{(n-1)},
    \qquad
    \|\boldsymbol\rho_i\|_2\leq\mathcal D_i^{(n)} .
    \label{eq:reference-order-n-remainder}
\end{equation}
Subtracting this expression from the cached update yields
\begin{align}
    \widetilde{\mathbf x}_{i+1}-\mathbf x(t_{i+1})
    ={}&\widetilde{\mathbf x}_i-\mathbf x(t_i) \notag\\
    &+h_i\left[
        \widetilde{\mathbf v}_i
        -v_\theta(\widetilde{\mathbf x}_i,t_i,\mathbf c)
    \right] \notag\\
    &+h_i\left[
        v_\theta(\widetilde{\mathbf x}_i,t_i,\mathbf c)
        -v_\theta(\mathbf x(t_i),t_i,\mathbf c)
    \right] \notag\\
    &+h_i\left[
        v_\theta(\mathbf x(t_i),t_i,\mathbf c)
        -v^\star(\mathbf x(t_i),t_i,\mathbf c)
    \right]
    -\boldsymbol\rho_i .
    \label{eq:continuous-error-decomposition}
\end{align}
Applying the triangle inequality and A1--A4 gives the one-step recursion
\begin{equation}
    \overline{\Delta}_{i+1}
    \leq
    \left(1+|h_i|\Lambda_i\right)\overline{\Delta}_i
    +z_i|h_i|E_i
    +|h_i|\eta_i
    +\mathcal D_i^{(n)} .
    \label{eq:continuous-error-recursion}
\end{equation}
Unrolling Eq.~(\ref{eq:continuous-error-recursion}) from $i=0$ to $T-1$
with $\overline{\Delta}_0=0$, using the same induction argument as in
Section~\ref{app:proof-terminal-bound}, proves
Eq.~(\ref{eq:continuous-terminal-bound}).
\end{proof}

To make the accumulated discretization terms explicit, suppose
$\Lambda_i\leq\Lambda$, $\eta_i\leq\eta$, and
$M_i^{(k)}\leq M^{(k)}$.  Let
$H:=\sum_{i=0}^{T-1}|h_i|$ and $h_{\max}:=\max_i|h_i|$.  Since
$1+a\leq\exp(a)$, Theorem~\ref{thm:price-continuous-terminal-bound} further
implies
\begin{equation}
    \overline{\Delta}_T
    \leq e^{\Lambda H}
    \left(
        \sum_{i=0}^{T-1}z_i|h_i|E_i
        +\eta H
        +H\sum_{k=2}^{n}
        \frac{M^{(k-1)}}{k!}h_{\max}^{k-1}
    \right).
    \label{eq:continuous-terminal-order-n}
\end{equation}
For $n=2$, Eq.~(\ref{eq:order-n-local-discretization}) reduces to
$\mathcal D_i^{(2)}=|h_i|^2M_i^{(1)}/2$, recovering the usual second-order
Taylor remainder.  Larger $n$ gives a finer decomposition of $\boldsymbol\rho_i$
and retains all corresponding terms in the multi-step terminal bound.  Since
the numerical update remains Euler, the leading discretization term is still
$O(h_{\max})$ globally; increasing the expansion order does not by itself
change the solver order.

\section{Experimental Settings}
\label{app:experimental-settings}

\subsection{Metrics}
\label{app:metrics}

We evaluate the allocation objective through fidelity to the full-computation
output and separately assess reference-free generation quality.  For text-to-image generation, we use
CLIP Score, CycleReward, and HPS v2.1 to measure prompt alignment and perceptual
preference.  For both image and video generation, the corresponding 50-step
full-computation output is treated as the paired reference for LPIPS, SSIM, and
PSNR.  Video generation quality is additionally evaluated using seven VBench
dimensions.  Unless otherwise stated, all metrics are averaged over the full
evaluation prompt set.

\paragraph{CLIP Score.}
CLIP Score~\citep{radford2021learning} measures text--image alignment through
the cosine similarity between pretrained CLIP embeddings of the input prompt
and generated image.  We report results using both the base and large visual
encoders, denoted as CLIP-B and CLIP-L, respectively.  Higher scores indicate
stronger semantic correspondence with the prompt.

\paragraph{CycleReward.}
CycleReward~\citep{bahng2025cycle} is a learned image--text alignment metric
trained on preferences derived from cycle consistency rather than direct human
annotations.  It rewards generated images whose visual content supports an
accurate reconstruction of the conditioning text, making it particularly
sensitive to detailed prompt compliance.  Higher scores indicate better
image--text alignment.

\paragraph{HPS v2.1.}
Human Preference Score v2.1 (HPS v2.1)~\citep{wu2023human} evaluates generated
images with a CLIP-based preference model trained to predict human choices.
It captures perceptual quality and semantic agreement with the input prompt;
higher values indicate stronger predicted human preference.

\paragraph{LPIPS.}
Learned Perceptual Image Patch Similarity
(LPIPS)~\citep{zhang2018unreasonable} compares a generated output $I$ with its
full-computation reference $I^\star$ using deep feature representations:
\begin{equation}
    \operatorname{LPIPS}(I,I^\star)
    =\sum_{\ell}\alpha_\ell\,
    \operatorname{Dist}\!\left(
        F_\ell(I),F_\ell(I^\star)
    \right),
    \label{eq:metric-lpips}
\end{equation}
where $F_\ell$ denotes the feature map at layer $\ell$ and $\alpha_\ell$ is
its learned weight.  Lower LPIPS indicates greater perceptual similarity.

\paragraph{SSIM.}
The Structural Similarity Index Measure
(SSIM)~\citep{wang2004image} evaluates luminance, contrast, and structural
agreement between an output $x$ and its reference $y$:
\begin{equation}
    \operatorname{SSIM}(x,y)
    =\frac{(2\mu_x\mu_y+C_1)(2\sigma_{xy}+C_2)}
    {(\mu_x^2+\mu_y^2+C_1)(\sigma_x^2+\sigma_y^2+C_2)},
    \label{eq:metric-ssim}
\end{equation}
where $\mu_x$ and $\mu_y$ are the means, $\sigma_x^2$ and $\sigma_y^2$ are
the variances, $\sigma_{xy}$ is the covariance, and $C_1,C_2$ are stability
constants.  Higher SSIM indicates stronger structural consistency.

\paragraph{PSNR.}
Peak Signal-to-Noise Ratio (PSNR) measures pixel-level reconstruction fidelity:
\begin{equation}
    \operatorname{PSNR}(x,y)
    =10\log_{10}\!\left(\frac{R^2}{\operatorname{MSE}(x,y)}\right),
    \label{eq:metric-psnr}
\end{equation}
where $R$ is the maximum representable pixel value and
$\operatorname{MSE}(x,y)$ is the mean squared error.  Higher PSNR indicates
smaller pixel-level distortion.  For videos, LPIPS, SSIM, and PSNR are first
computed frame by frame and then averaged across frames and samples.

\paragraph{VBench.}
VBench~\citep{huang2024vbench} provides a multidimensional evaluation of video
generation quality.  We use its official implementation and report the seven
reference-free dimensions under our custom-input evaluation protocol: Subject Consistency,
Background Consistency, Temporal Flickering, Motion Smoothness, Dynamic Degree,
Aesthetic Quality, and Imaging Quality.  The VBench score reported in our
experiments aggregates only these seven dimensions, rather than the complete
16-dimensional suite. The remaining nine dimensions require the official
prompt suite under the standard evaluation protocol and are not evaluated
here. Prompt selection details are provided in
Appendix~\ref{app:wan-more-qualitative}. Higher values indicate better
video quality on the evaluated dimensions.

\subsection{Model Configuration}
\label{app:model-configuration}

The full-computation budget $B$ specifies how many denoising steps execute the
transformer stack; the remaining steps reuse a cached hidden-state residual.
\methodname{} allocates full evaluations online using the calibrated
terminal-risk score. For every model, we use the same 32-prompt calibration set
to estimate local sensitivity $L_i$ from uncached trajectories and construct
each budget-specific risk bank $\mathbf R^{(B)}$. For the image models,
the 32 calibration prompts are randomly sampled from
PartiPrompts~\citep{yu2022scaling}; the 80
prompts used in Figure~\ref{fig:price-observations} (right) are drawn from
PartiPrompts in the same way. Calibration and evaluation
prompts do not overlap. We freeze all calibration outputs before evaluation
and use no quality metrics during calibration.
Table~\ref{tab:price-model-configuration} lists the configurations.

\begin{table}[!htbp]
    \centering
    \caption{\methodname{} configuration across different models.  $N_L$ and
    $N_{\mathrm{bank}}$ denote the numbers of calibration prompts used to
    estimate local sensitivity $L_i$ and construct each risk bank, respectively.}
    \label{tab:price-model-configuration}
    \setlength{\tabcolsep}{8pt}
    \renewcommand{\arraystretch}{1.08}
    \begin{tabular}{lccc}
        \toprule
        \textbf{Model} & \textbf{Budget $B$} & \boldmath$\mathbf{N_L}$ & \boldmath$\mathbf{N_{\mathrm{bank}}}$ \\
        \midrule
        FLUX.1-dev & $\{9,15,21\}$ & 32 & 32 \\
        Qwen-Image & $\{7,13\}$    & 32 & 32 \\
        Wan2.1     & $\{13,21\}$   & 32 & 32 \\
        \bottomrule
    \end{tabular}
\end{table}

\subsection{Baseline Settings}
\label{app:baseline-settings}

All caching baselines are implemented using their official codebases.  For
threshold-based methods, we tune the control threshold separately for each
model and target budget so that the realized mean NFE matches $B$ as closely as
possible; individual samples may still have different NFEs because these
baselines make input-dependent decisions.  In contrast, \methodname{} satisfies
$B$ exactly for every sample.  For TaylorSeer, $S$ denotes the caching interval
and $O$ denotes \texttt{max\_order}.  The final frozen settings used in our
experiments are described below.
For ERTACache on FLUX.1-dev, the cache schedule shipped with the official
repository is calibrated for a 28-step sampler; we therefore re-run its
offline schedule calibration on our 50-step grid for each budget. The official TaylorSeer and
ERTACache repositories do not support Qwen-Image, so we re-implement both
methods for Qwen-Image following their official implementations, with the
forecasting rule of TaylorSeer unchanged.

\paragraph{FLUX.1-dev.}
At $B=9$, TeaCache uses $\delta=1.202$, TaylorSeer uses $S=10$ and $O=2$,
SeaCache uses $\delta=0.956$, MagCache uses $K=5$ with $\delta=2.0109$,
and SenCache uses $\delta=2896.31$.  At $B=15$, TeaCache uses
$\delta=0.600$, TaylorSeer uses $S=5$ and $O=2$, SeaCache uses
$\delta=0.490$, MagCache uses $K=5$ with $\delta=0.16471$, and SenCache uses
$\delta=608.874$.  At $B=21$, TeaCache uses $\delta=0.380$, TaylorSeer uses
$S=3$ and $O=2$, SeaCache uses $\delta=0.290$, MagCache uses $K=5$ with
$\delta=0.05439$, and SenCache uses $\delta=256$.

\paragraph{Qwen-Image.}
At $B=7$, TeaCache uses $\delta=1.024$, and TaylorSeer uses $S=12$ and
$O=2$.  At $B=13$, TeaCache uses $\delta=0.508$, and TaylorSeer uses $S=5$
and $O=2$.

\paragraph{Wan2.1.}
At $B=13$, TeaCache, SeaCache, and MagCache use $\delta=0.250$,
$\delta=0.53125$, and $(K,\delta)=(5,0.1875)$, respectively.  At $B=21$,
their corresponding settings are $\delta=0.125$, $\delta=0.250$, and
$(K,\delta)=(5,0.125)$.

The official repositories used for all caching baselines are:
\begin{itemize}
    \setlength{\itemsep}{0pt}
    \setlength{\parskip}{0pt}
    \setlength{\topsep}{2pt}
    \item \textbf{TeaCache}: \url{https://github.com/ali-vilab/TeaCache}
    \item \textbf{TaylorSeer}: \url{https://github.com/Shenyi-Z/TaylorSeer}
    \item \textbf{SeaCache}: \url{https://github.com/jiwoogit/SeaCache}
    \item \textbf{MagCache}: \url{https://github.com/Zehong-Ma/MagCache}
    \item \textbf{SenCache}: \url{https://github.com/vita-epfl/SenCache}
    \item \textbf{BudCache}: \url{https://github.com/Westlake-AGI-Lab/BudCache}
    \item \textbf{ERTACache}: \url{https://github.com/bytedance/ERTACache}
\end{itemize}

\subsection{Hardware and Time Cost}
\label{app:hardware-time-cost}

The text-to-image experiments are executed on NVIDIA A100-SXM4 GPUs with
80~GB memory, while the Wan2.1 experiments use eight Huawei Ascend 910B3 NPUs
with 64~GB HBM each.  Because the available number of A100 GPUs varied across
individual jobs, we normalize the FLUX.1-dev and Qwen-Image costs to a
two-A100 configuration for consistent reporting.  Wan2.1 is reported using
the actual eight-NPU configuration.

Table~\ref{tab:price-hardware-time-cost} summarizes the resulting generation
cost.  The estimates use the measured per-sample end-to-end latency reported
in the main paper, the evaluation-set sizes (200 DrawBench prompts for image
generation and 100 VBench prompts for video generation), and ideal data
parallelism across the listed devices.  They additionally include the
budget-specific 32-prompt risk-bank construction and amortize the shared
32-prompt estimation of local sensitivity $L_i$ across the evaluated budgets.  Model loading and
metric post-processing are excluded because they are independent of the cache
budget.

\begin{table}[!htbp]
    \centering
    \caption{Hardware configuration and estimated time cost of \methodname{}.
    Image-model costs are normalized to two A100 GPUs; video-model costs use
    eight Ascend 910B3 NPUs.  The reported hours cover calibration and sample
    generation but exclude model loading and metric post-processing.}
    \label{tab:price-hardware-time-cost}
    \setlength{\tabcolsep}{7pt}
    \renewcommand{\arraystretch}{1.08}
    \begin{tabular}{llcc}
        \toprule
        \textbf{Model} & \textbf{Hardware Config.} & \textbf{Budget $B$} & \textbf{Time Cost (h)} \\
        \midrule
        \multirow{3}{*}{FLUX.1-dev}
            & \multirow{3}{*}{$2\times$ A100 80GB} & 9  & $\approx 0.18$ \\
            &                                           & 15 & $\approx 0.21$ \\
            &                                           & 21 & $\approx 0.29$ \\
        \midrule
        \multirow{2}{*}{Qwen-Image}
            & \multirow{2}{*}{$2\times$ A100 80GB} & 7  & $\approx 0.21$ \\
            &                                           & 13 & $\approx 0.32$ \\
        \midrule
        \multirow{2}{*}{Wan2.1}
            & \multirow{2}{*}{$8\times$ Ascend 910B3} & 13 & $\approx 0.46$ \\
            &                                             & 21 & $\approx 0.63$ \\
        \bottomrule
    \end{tabular}
\end{table}

\section{Additional Experimental Results}
\label{app:additional-results}

\subsection{More Qualitative Results on Wan2.1}
\label{app:wan-more-qualitative}

\paragraph{Prompt selection.}
Following the selection protocol of BAG~\citep{zhao2026bag}, we construct the
100-prompt evaluation set by sampling uniformly across the 19 categories in
the VBench prompt pool. We also follow its prompt-isolation rules when
separating evaluation from calibration: a calibration prompt is excluded if
it is identical to an evaluation prompt, forms a substring pair with one,
or shares the same base sentence while differing only in style or camera
suffixes. These checks keep the calibration and evaluation sets disjoint.

We evaluate all seven reported VBench dimensions on Wan2.1 using the same two
budgets and protocol as in the main paper. Tables~\ref{tab:wan-vbench-b13}
and~\ref{tab:wan-vbench-b21} report the results at $B=13$ and $B=21$,
respectively.

\begin{table}[H]
    \centering
    \caption{Complete VBench results on Wan2.1 at $B=13$.  All values are
    reported as percentages.}
    \label{tab:wan-vbench-b13}
    \setlength{\tabcolsep}{4.8pt}
    \renewcommand{\arraystretch}{1.18}
    \resizebox{\linewidth}{!}{%
    \begin{tabular}{lrrrrrrrr}
        \toprule
        \textbf{Method} & \textbf{Subject} & \textbf{Background}
        & \textbf{Motion} & \textbf{Flickering} & \textbf{Dynamic}
        & \textbf{Aesthetic} & \textbf{Imaging} & \textbf{Average} \\
        \midrule
        Vanilla 13 steps                     & 90.67 & 94.02 & 96.89 & 95.13 & 94.00 & 55.50 & 60.19 & 83.77 \\
        SeaCache $(\delta=0.53)$          & 92.33 & 94.91 & 98.07 & 96.76 & 87.00 & 54.20 & 66.07 & 84.19 \\
        MagCache $(K=5,\delta=0.19)$      & 92.23 & 94.80 & 98.02 & 96.82 & 88.00 & 53.95 & 63.95 & 83.97 \\
        BudCache $(B=13)$                    & 90.63 & 93.42 & 97.96 & 96.73 & 76.00 & 52.10 & 66.23 & 81.87 \\
        TeaCache $(\delta=0.25)$             & 92.36 & 95.00 & 97.98 & 96.72 & 83.00 & 54.17 & 64.68 & 83.41 \\
        ERTACache $(B=13)$                   & 89.70 & 93.16 & 97.88 & 96.70 & 76.00 & 50.76 & 65.76 & 81.42 \\
        \rowcolor{blue!15}
        \textbf{PRICE} $(B=13)$              & 90.12 & 93.65 & 97.88 & 96.67 & 80.00 & 50.07 & 65.47 & 81.98 \\
        \bottomrule
    \end{tabular}%
    }
\end{table}

\begin{table}[H]
    \centering
    \caption{Complete VBench results on Wan2.1 at $B=21$.  All values are
    reported as percentages.}
    \label{tab:wan-vbench-b21}
    \setlength{\tabcolsep}{4.8pt}
    \renewcommand{\arraystretch}{1.18}
    \resizebox{\linewidth}{!}{%
    \begin{tabular}{lrrrrrrrr}
        \toprule
        \textbf{Method} & \textbf{Subject} & \textbf{Background}
        & \textbf{Motion} & \textbf{Flickering} & \textbf{Dynamic}
        & \textbf{Aesthetic} & \textbf{Imaging} & \textbf{Average} \\
        \midrule
        Vanilla 21 steps                     & 91.26 & 94.29 & 97.45 & 95.67 & 91.00 & 56.74 & 63.00 & 84.20 \\
        MagCache $(K=5,\delta=0.13)$        & 93.00 & 95.15 & 97.98 & 96.50 & 91.00 & 56.30 & 66.98 & 85.27 \\
        BudCache $(B=21)$                    & 93.07 & 95.12 & 98.05 & 96.59 & 91.00 & 56.17 & 66.96 & 85.28 \\
        TeaCache $(\delta=0.13)$            & 92.80 & 95.09 & 97.94 & 96.51 & 89.00 & 56.13 & 66.51 & 84.85 \\
        ERTACache $(B=21)$                   & 92.66 & 94.85 & 98.04 & 96.60 & 90.00 & 55.43 & 66.95 & 84.93 \\
        SeaCache $(\delta=0.25)$             & 93.03 & 95.13 & 98.01 & 96.51 & 91.00 & 56.28 & 67.14 & 85.30 \\
        \rowcolor{blue!15}
        \textbf{PRICE} $(B=21)$              & 92.47 & 94.74 & 98.02 & 96.55 & 91.00 & 55.11 & 67.25 & 85.02 \\
        \bottomrule
    \end{tabular}%
    }
\end{table}

At $B=13$, \methodname{} obtains an average VBench score of $81.98\%$, which is
$2.21$ percentage points below the strongest caching baseline, SeaCache at
$84.19\%$.  Its dimension-wise scores remain comparable to the matched-budget
baselines while it achieves the best reconstruction fidelity in Table~\ref{tab:wan_video}.  At $B=21$,
\methodname{} reaches $85.02\%$, remaining within $0.28$ percentage points of
the best result, SeaCache at $85.30\%$, while attaining the highest Imaging
Quality score of $67.25\%$.  These per-dimension results indicate competitive video quality at both
budgets, alongside the reconstruction fidelity that \methodname{} targets.

\subsection{Additional Ablation Results}
\label{app:additional-ablation-results}

The full risk-score ablation on FLUX.1-dev covers $B\in\{9,15,21\}$.
The complete score gives the best reconstruction fidelity at all three budgets
(Table~\ref{tab:additional-ri-ablation}). Local discrepancy $S_i$ is the
strongest overall component, and omitting it substantially degrades fidelity.
As in the main $B=9$ ablation, solver scaling and downstream propagation help
translate this local signal into an estimate of final-output error.

\begin{table}[!htbp]
    \centering
    \caption{
        Additional ablation of the risk-index formulation on
        \textbf{FLUX.1-dev} at $B\in\{9,15,21\}$. All variants satisfy the exact requested budget.
        Gray rows denote the complete formulation (best: bold; second best:
        underlined).
    }
    \label{tab:additional-ri-ablation}
    \small
    \setlength{\tabcolsep}{7pt}
    \renewcommand{\arraystretch}{1.08}
    \begin{tabular}{@{}c l ccc@{}}
        \toprule
        \textbf{Budget}
        & \textbf{Risk index $R_i$}
        & \textbf{LPIPS} $\downarrow$
        & \textbf{SSIM} $\uparrow$
        & \textbf{PSNR} $\uparrow$ \\
        \midrule
        9  & $w_i$                       & 0.5406 & 0.6384 & 18.913 \\
        9  & $S_i$                       & \underline{0.3321} & \underline{0.7322} & 19.262 \\
        9  & $w_iS_i$                    & 0.3508 & 0.7265 & \underline{20.011} \\
        9  & $w_i\lvert h_i\rvert$      & 0.5282 & 0.6700 & 18.823 \\
        9  & $\lvert h_i\rvert S_i$     & 0.3655 & 0.7248 & 18.277 \\
        \rowcolor{black!15}
        9  & $\boldsymbol{w_i\lvert h_i\rvert S_i}$
                                            & \textbf{0.2869} & \textbf{0.7619} & \textbf{21.429} \\
        \midrule
        15 & $w_i$                       & 0.4653 & 0.6893 & 20.952 \\
        15 & $S_i$                       & \underline{0.1712} & \underline{0.8425} & 23.691 \\
        15 & $w_iS_i$                    & 0.2627 & 0.7882 & \underline{23.889} \\
        15 & $w_i\lvert h_i\rvert$      & 0.5148 & 0.6808 & 19.057 \\
        15 & $\lvert h_i\rvert S_i$     & 0.2249 & 0.8055 & 21.092 \\
        \rowcolor{black!15}
        15 & $\boldsymbol{w_i\lvert h_i\rvert S_i}$
                                            & \textbf{0.1604} & \textbf{0.8526} & \textbf{25.089} \\
        \midrule
        21 & $w_i$                       & 0.2876 & 0.7764 & 23.405 \\
        21 & $S_i$                       & \underline{0.0861} & \underline{0.8820} & \underline{26.446} \\
        21 & $w_iS_i$                    & 0.1843 & 0.8353 & 26.340 \\
        21 & $w_i\lvert h_i\rvert$      & 0.4166 & 0.7304 & 20.667 \\
        21 & $\lvert h_i\rvert S_i$     & 0.1547 & 0.8544 & 23.698 \\
        \rowcolor{black!15}
        21 & $\boldsymbol{w_i\lvert h_i\rvert S_i}$
                                            & \textbf{0.0788} & \textbf{0.9172} & \textbf{28.513} \\
        \bottomrule
    \end{tabular}
\end{table}

\begin{table}[!htbp]
    \centering
    \caption{
        Additional ablation of threshold allocation on \textbf{FLUX.1-dev} at
        $B\in\{9,15,21\}$. Global uses one quantile over the complete risk bank,
        whereas Non-global recomputes a suffix-specific quantile from the remaining
        quota and eligible positions. Gray rows denote the proposed Non-global rule.
    }
    \label{tab:additional-dynamic-ablation}
    \small
    \setlength{\tabcolsep}{5pt}
    \renewcommand{\arraystretch}{1.08}
    \begin{tabular}{@{}c l c c ccc@{}}
        \toprule
        \textbf{Budget}
        & \textbf{Choices}
        & \textbf{Variant}
        & \textbf{Mean NFE}
        & \textbf{LPIPS} $\downarrow$
        & \textbf{SSIM} $\uparrow$
        & \textbf{PSNR} $\uparrow$ \\
        \midrule
        9  & Global  & $\tau=F^{-1}(m/n)$     & 9.00  & 0.3928 & 0.7144 & 19.359 \\
        \rowcolor{black!15}
        9  & \textbf{Non-global} & $\boldsymbol{\tau_i=F_i^{-1}(m_i/n_i)}$ & 9.00  & \textbf{0.2869} & \textbf{0.7619} & \textbf{21.429} \\
        \midrule
        15 & Global  & $\tau=F^{-1}(m/n)$     & 15.00 & 0.1812 & 0.8394 & 24.748 \\
        \rowcolor{black!15}
        15 & \textbf{Non-global} & $\boldsymbol{\tau_i=F_i^{-1}(m_i/n_i)}$ & 15.00 & \textbf{0.1604} & \textbf{0.8526} & \textbf{25.089} \\
        \midrule
        21 & Global  & $\tau=F^{-1}(m/n)$      & 21.00 & 0.0893 & 0.9077 & 28.075 \\
        \rowcolor{black!15}
        21 & \textbf{Non-global} & $\boldsymbol{\tau_i=F_i^{-1}(m_i/n_i)}$ & 21.00 & \textbf{0.0788} & \textbf{0.9172} & \textbf{28.513} \\
        \bottomrule
    \end{tabular}
\end{table}

Table~\ref{tab:additional-dynamic-ablation} compares a Global threshold,
$\tau=F^{-1}(m/n)$, with the proposed Non-global suffix threshold,
$\tau_i=F_i^{-1}(m_i/n_i)$; both use the same feasibility rules and
therefore exactly $B$ full evaluations. The Non-global rule improves
LPIPS, SSIM, and PSNR at every budget; its LPIPS decreases from $0.3928$ to
$0.2869$ at $B=9$, from $0.1812$ to $0.1604$ at $B=15$, and from $0.0893$
to $0.0788$ at $B=21$. Under the same exact budget, these results support adjusting the risk threshold to the
remaining cache quota and eligible suffix.

\paragraph{Measured propagation profile.}\leavevmode\label{app:measured-propagation}%
We replace the analytic weight $w_i$ with a measured one. On each of the 32
calibration prompts and for each eligible position $i$, we perturb the state
after the solver update of step $i$ by $\delta\mathbf x_{i+1}$, of fixed norm
and in the direction of the cache error at that step, compute all remaining
steps in full, and record
$G_i=\|\widetilde{\mathbf x}_T-\mathbf x_T^\star\|_2/\|\delta\mathbf x_{i+1}\|_2$.
The median over prompts, $\bar G_i$, replaces $w_i$ in the risk score, and the
risk bank is rebuilt for each budget. In Table~\ref{tab:measured-propagation},
the measured weight improves PSNR over the unweighted score at every budget,
and the analytic weight $w_i$ gives the best fidelity on all three metrics.

\begin{table}[!htb]
    \centering
    \caption{Risk score with the analytic propagation weight $w_i$, with the
    measured profile $\bar G_i$, and without a propagation weight on
    \textbf{FLUX.1-dev}.}
    \label{tab:measured-propagation}
    \setlength{\tabcolsep}{4pt}
    \renewcommand{\arraystretch}{1.10}
    \resizebox{\linewidth}{!}{%
    \begin{tabular}{l|ccc|ccc|ccc}
        \toprule
        & \multicolumn{3}{c|}{$B=9$} & \multicolumn{3}{c|}{$B=15$} & \multicolumn{3}{c}{$B=21$} \\
        \textbf{Risk score}
        & \textbf{LPIPS}$\downarrow$ & \textbf{SSIM}$\uparrow$ & \textbf{PSNR}$\uparrow$
        & \textbf{LPIPS}$\downarrow$ & \textbf{SSIM}$\uparrow$ & \textbf{PSNR}$\uparrow$
        & \textbf{LPIPS}$\downarrow$ & \textbf{SSIM}$\uparrow$ & \textbf{PSNR}$\uparrow$ \\
        \midrule
        $S_i\lvert h_i\rvert$ (no propagation weight)
        & 0.3655 & 0.7248 & 18.28 & 0.2249 & 0.8055 & 21.09 & 0.1547 & 0.8544 & 23.70 \\
        $S_i\lvert h_i\rvert\bar G_i$ (measured)
        & 0.3348 & 0.7299 & 20.23 & 0.2321 & 0.8025 & 24.27 & 0.1303 & 0.8700 & 27.64 \\
        $S_i\lvert h_i\rvert w_i$ (\methodname{})
        & \textbf{0.2869} & \textbf{0.7619} & \textbf{21.43}
        & \textbf{0.1604} & \textbf{0.8526} & \textbf{25.09}
        & \textbf{0.0788} & \textbf{0.9172} & \textbf{28.51} \\
        \bottomrule
    \end{tabular}%
    }
\end{table}

\subsection{Analysis of the Risk Score and the Controller}\label{app:risk-controller-analysis}

\begin{figure*}[h!]
    \centering
    \includegraphics[width=\textwidth]{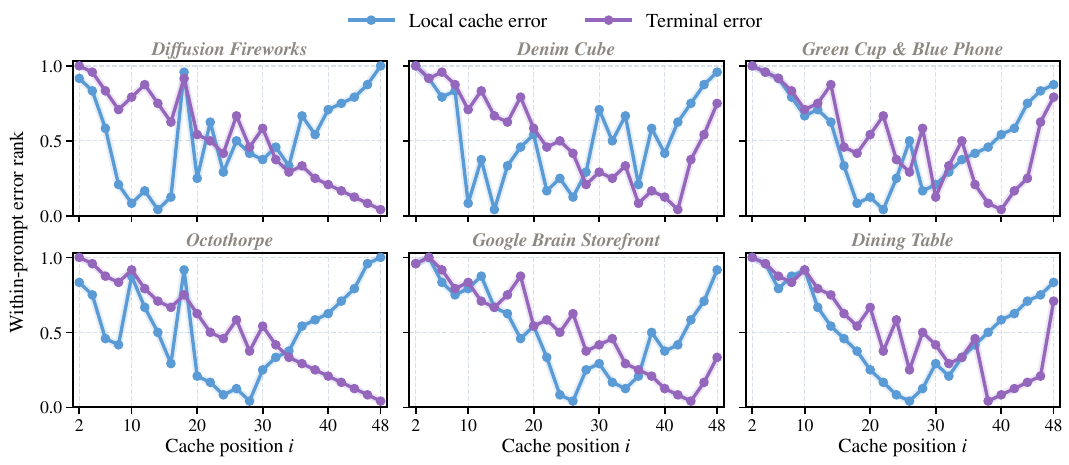}
    \caption{More experiments for Figure~\ref{fig:local-vs-terminal-error} on FLUX.1-dev (left), Qwen-Image (middle), and Wan2.1 (right).}
    \label{fig:appendix-fig2-selected}
\end{figure*}

\paragraph{More experiments for Figure~\ref{fig:local-vs-terminal-error}.}\leavevmode\label{app:cross-model-single-reuse}%
Figure~\ref{fig:appendix-fig2-selected} repeats the single-step
intervention of Figure~\ref{fig:local-vs-terminal-error} on additional
prompts for FLUX.1-dev, Qwen-Image, and Wan2.1.

\paragraph{Mismatch between the risk bank and adaptive inference.}\leavevmode\label{app:bank-mismatch}%
Table~\ref{tab:ks-distance} compares the risks stored in the bank (32
calibration prompts, uniform schedule) with the risks computed during
adaptive inference on the 200 DrawBench prompts at $B=9$, recorded before
each decision. The two-sample Kolmogorov--Smirnov distance $D_i$ ranges from
$0.21$ to $0.67$ (median $0.37$), and $D_2=0.32$ before any cache decision is
made. The controller tolerates this mismatch because $\tau_i$ pools the bank
over all remaining positions and its quantile level $m_i/n_i$ is updated
after every decision: forced reuse overrides $9\%$ of the decisions in which
the threshold would have chosen full computation at $B=9$ and none at
$B=21$, and forced full computation never occurs.
Table~\ref{tab:no-budget} relaxes the exact budget. Without forced
reuse (soft budget: the rule $z_i=1$ for $m_i=n_i$ is dropped), \methodname{}
may keep computing after the quota is used up: the mean NFE rises to $10.63$
($9$--$12$ per prompt) and PSNR to $22.29$~dB, so the extra fidelity comes
from extra computation. With a constant level $p=0.9648$ (mean NFE $9$ on
calibration prompts) and no feasibility rules, fidelity is lower at the
same mean NFE. We therefore keep the exact budget, which makes the cost of
every sample predictable.

\begin{table}[!htb]
    \centering
    \caption{Kolmogorov--Smirnov distance $D_i$ between the bank risks and the
    risks observed during adaptive inference at each eligible position $i$
    (\textbf{FLUX.1-dev}, $B=9$). $^\dagger$Positions computed in full by the
    uniform collection schedule.}
    \label{tab:ks-distance}
    \small
    \setlength{\tabcolsep}{4.2pt}
    \renewcommand{\arraystretch}{1.0}
    \begin{tabular}{l*{12}{c}}
        \toprule
        $i$   & 2 & 3 & 4 & 5$^\dagger$ & 6 & 7 & 8 & 9 & 10 & 11 & 12 & 13$^\dagger$ \\
        $D_i$ & 0.321 & 0.211 & 0.310 & 0.295 & 0.229 & 0.449 & 0.540 & 0.665 & 0.340 & 0.299 & 0.452 & 0.236 \\
        \midrule
        $i$   & 14 & 15 & 16 & 17 & 18 & 19 & 20 & 21$^\dagger$ & 22 & 23 & 24 & 25 \\
        $D_i$ & 0.244 & 0.623 & 0.426 & 0.386 & 0.325 & 0.360 & 0.392 & 0.629 & 0.455 & 0.246 & 0.321 & 0.436 \\
        \midrule
        $i$   & 26 & 27 & 28 & 29$^\dagger$ & 30 & 31 & 32 & 33 & 34 & 35 & 36 & 37$^\dagger$ \\
        $D_i$ & 0.301 & 0.274 & 0.409 & 0.509 & 0.465 & 0.265 & 0.545 & 0.450 & 0.380 & 0.335 & 0.341 & 0.254 \\
        \midrule
        $i$   & 38 & 39 & 40 & 41 & 42 & 43 & 44 & 45$^\dagger$ & 46 & 47 & 48 & \\
        $D_i$ & 0.235 & 0.452 & 0.275 & 0.399 & 0.369 & 0.455 & 0.235 & 0.320 & 0.380 & 0.375 & 0.369 & \\
        \bottomrule
    \end{tabular}
\end{table}

\begin{figure}[!htb]
    \centering
    \includegraphics[width=\linewidth]{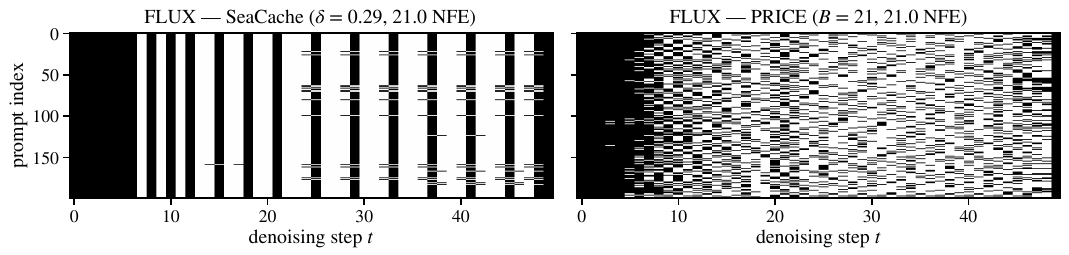}
    \caption{Per-prompt schedules on \textbf{FLUX.1-dev} at 21 NFE. Each
    row is one of the 200 DrawBench prompts and each column is one denoising
    step; black cells mark full computation. Left: SeaCache
    ($\delta=0.29$, mean NFE $21.0$). Right: \methodname{} ($B=21$).}
    \label{fig:schedule-map}
\end{figure}

\paragraph{Schedule variation across prompts.}\leavevmode\label{app:schedule-variation}%
Table~\ref{tab:distinct-schedules} counts the distinct schedules selected for
the 200 DrawBench prompts, with SeaCache tuned to the same mean NFE as a
reference, and Figure~\ref{fig:schedule-map} visualizes the schedules at 21
NFE. \methodname{} selects a different schedule for most prompts while using
exactly $B$ full evaluations for each.

\begin{table}[!htb]
    \begin{minipage}[t]{0.575\linewidth}
        \centering
        \caption{\methodname{} with and without the exact budget on
        \textbf{FLUX.1-dev} at $B=9$.}
        \label{tab:no-budget}
        \small
        \setlength{\tabcolsep}{2.2pt}
        \renewcommand{\arraystretch}{1.08}
        \begin{tabular}{@{}l cccc@{}}
            \toprule
            \textbf{Variant} & \shortstack{\textbf{Mean}\\\textbf{NFE}} & \textbf{LPIPS} $\downarrow$ & \textbf{SSIM} $\uparrow$ & \textbf{PSNR} $\uparrow$ \\
            \midrule
            \shortstack[l]{Constant level $p$,\\no feasibility rules} & 9 & 0.3230 & 0.7289 & 20.14 \\
            \methodname{} (exact budget) & 9 & 0.2869 & 0.7619 & 21.43 \\
            \methodname{} w/o forced reuse & 10.63 & 0.2578 & 0.7883 & 22.29 \\
            \bottomrule
        \end{tabular}
    \end{minipage}\hfill
    \begin{minipage}[t]{0.405\linewidth}
        \centering
        \caption{Number of distinct schedules among the 200 DrawBench prompts
        on \textbf{FLUX.1-dev}.}
        \label{tab:distinct-schedules}
        \small
        \setlength{\tabcolsep}{4.2pt}
        \renewcommand{\arraystretch}{1.08}
        \begin{tabular}{@{}c cc@{}}
            \toprule
            \textbf{Budget} & \shortstack{\textbf{SeaCache}\\\textbf{(matched mean NFE)}} & \textbf{\methodname{}} \\
            \midrule
            $B=9$  & 8 & \textbf{166} \\
            $B=15$ & 6 & \textbf{146} \\
            $B=21$ & 6 & \textbf{185} \\
            \bottomrule
        \end{tabular}
    \end{minipage}
\end{table}

\subsection{Additional Quantitative Comparisons}\label{app:more-comparisons}

\paragraph{Statistical significance.}\leavevmode\label{app:significance}%
Table~\ref{tab:significance} reports paired tests between \methodname{} and
each baseline on the evaluation prompts (200 DrawBench prompts for FLUX.1-dev
and 100 VBench prompts for Wan2.1). \methodname{} is significantly better in
37 of the 48 comparisons and never significantly worse.

\begin{table}[!htb]
    \centering
    \caption{Paired comparison between \methodname{} and each baseline.
    Entries are mean paired differences; positive values favor \methodname{}.
    Significance is from a two-sided paired Wilcoxon signed-rank test with
    Holm correction:
    $^{***}p<10^{-3}$, $^{**}p<10^{-2}$, $^{*}p<0.05$, ns: not significant.}
    \label{tab:significance}
    \setlength{\tabcolsep}{4.6pt}
    \renewcommand{\arraystretch}{1.10}
    \begin{tabular}{l|lll|lll}
        \toprule
        \textbf{FLUX.1-dev}
        & \multicolumn{3}{c|}{$B=9$} & \multicolumn{3}{c}{$B=21$} \\
        \textbf{Baseline}
        & \textbf{PSNR}$\uparrow$ & \textbf{SSIM}$\uparrow$ & \textbf{LPIPS}$\downarrow$
        & \textbf{PSNR}$\uparrow$ & \textbf{SSIM}$\uparrow$ & \textbf{LPIPS}$\downarrow$ \\
        \midrule
        TaylorSeer
        & $+4.74^{***}$ & $+0.0852^{***}$ & $+0.0977^{***}$
        & $+1.47^{***}$ & $+0.0038^{*}$ & $+0.0006^{\text{ns}}$ \\
        SeaCache
        & $+1.69^{***}$ & $+0.0037^{\text{ns}}$ & $+0.0129^{*}$
        & $+0.51^{**}$ & $+0.0015^{\text{ns}}$ & $+0.0014^{\text{ns}}$ \\
        MagCache
        & $+1.97^{***}$ & $+0.0440^{***}$ & $+0.0559^{***}$
        & $+2.56^{***}$ & $+0.0208^{***}$ & $+0.0259^{***}$ \\
        SenCache
        & $+0.51^{**}$ & $+0.0074^{*}$ & $+0.0070^{*}$
        & $+0.24^{**}$ & $+0.0004^{\text{ns}}$ & $+0.0039^{\text{ns}}$ \\
        BudCache
        & $+2.34^{***}$ & $+0.0248^{***}$ & $+0.0443^{***}$
        & $+0.02^{\text{ns}}$ & $+0.0020^{*}$ & $+0.0040^{\text{ns}}$ \\
        \midrule
        \textbf{Wan2.1}
        & \multicolumn{3}{c|}{$B=13$} & \multicolumn{3}{c}{$B=21$} \\
        \textbf{Baseline}
        & \textbf{PSNR}$\uparrow$ & \textbf{SSIM}$\uparrow$ & \textbf{LPIPS}$\downarrow$
        & \textbf{PSNR}$\uparrow$ & \textbf{SSIM}$\uparrow$ & \textbf{LPIPS}$\downarrow$ \\
        \midrule
        SeaCache
        & $+2.04^{***}$ & $+0.0105^{***}$ & $+0.0088^{*}$
        & $+1.14^{***}$ & $+0.0021^{\text{ns}}$ & $+0.0002^{\text{ns}}$ \\
        MagCache
        & $+3.59^{***}$ & $+0.0512^{***}$ & $+0.0589^{***}$
        & $+2.58^{***}$ & $+0.0263^{***}$ & $+0.0169^{*}$ \\
        ERTACache
        & $+0.38^{*}$ & $+0.0188^{***}$ & $+0.0035^{\text{ns}}$
        & $+0.48^{**}$ & $+0.0199^{***}$ & $+0.0129^{*}$ \\
        \bottomrule
    \end{tabular}
\end{table}

\paragraph{Additional baselines on Qwen-Image.}\leavevmode\label{app:qwen-b7}%
Table~\ref{tab:qwen-b7} adds SeaCache, MagCache, SenCache, and BudCache on
Qwen-Image at $B=7$.

\begin{table}[!htb]
    \centering
    \caption{Additional baselines on \textbf{Qwen-Image} at $B=7$ (best:
    bold; second best: underlined).}
    \label{tab:qwen-b7}
    \setlength{\tabcolsep}{8pt}
    \renewcommand{\arraystretch}{1.08}
    \begin{tabular}{l c ccc}
        \toprule
        \textbf{Method} & \textbf{Speed} $\uparrow$
        & \textbf{LPIPS} $\downarrow$ & \textbf{SSIM} $\uparrow$ & \textbf{PSNR} $\uparrow$ \\
        \midrule
        \emph{Vanilla 7 steps} & 6.97$\times$ & 0.5377 & 0.5735 & 13.10 \\
        SeaCache               & 6.78$\times$ & 0.4037 & 0.6453 & 15.96 \\
        MagCache               & 6.88$\times$ & 0.5436 & 0.5550 & 13.36 \\
        SenCache               & 6.88$\times$ & \underline{0.3911} & \textbf{0.6562} & \underline{16.52} \\
        BudCache               & 6.88$\times$ & 0.3995 & 0.6462 & 15.99 \\
        \methodname{}          & 6.87$\times$ & \textbf{0.3877} & \underline{0.6491} & \textbf{16.94} \\
        \bottomrule
    \end{tabular}
\end{table}

\subsection{Relation to TeaCache}\label{app:teacache-relation}

Since $L_i$, $\lvert h_i\rvert$, and $w_i$ are precomputed, the decision rule
of \methodname{} can be rewritten as
\[
    R_i=L_i\,d_i\,\lvert h_i\rvert\,w_i\leq\tau_i
    \quad\Longleftrightarrow\quad
    d_i\leq\frac{\tau_i}{L_i\lvert h_i\rvert w_i},
\]
a test on the displacement since the last full evaluation, as in
TeaCache~\citep{liu2025timestep}, but with a threshold that varies with the
step through $L_i\lvert h_i\rvert w_i$ and with the remaining quota through
$\tau_i$. Table~\ref{tab:teacache-ablation} moves from TeaCache to
\methodname{} one component at a time.

\begin{table}[!htb]
    \centering
    \caption{From TeaCache to \methodname{} one component at a time on
    \textbf{FLUX.1-dev} ($B=9$).}
    \label{tab:teacache-ablation}
    \setlength{\tabcolsep}{5pt}
    \renewcommand{\arraystretch}{1.10}
    \resizebox{0.86\linewidth}{!}{%
    \begin{tabular}{l l l ccc}
        \toprule
        \textbf{Variant} & \textbf{Score} & \textbf{Threshold}
        & \textbf{LPIPS} $\downarrow$ & \textbf{SSIM} $\uparrow$ & \textbf{PSNR} $\uparrow$ \\
        \midrule
        TeaCache
        & TeaCache indicator & fixed tolerance
        & 0.4656 & 0.6541 & 15.66 \\
        TeaCache indicator in place of $R_i$
        & TeaCache indicator & suffix quantile
        & 0.3397 & 0.6972 & 19.00 \\
        TeaCache indicator in place of $d_i$
        & indicator $\times\,L_i\lvert h_i\rvert w_i$ & suffix quantile
        & 0.2953 & 0.7423 & 20.86 \\
        \methodname{}
        & $d_i\times L_i\lvert h_i\rvert w_i$ & suffix quantile
        & \textbf{0.2869} & \textbf{0.7619} & \textbf{21.43} \\
        \bottomrule
    \end{tabular}%
    }
\end{table}

\clearpage
\onecolumn
\section{Additional Qualitative Results}
\label{app:additional-qualitative-results}

\subsection{FLUX.1-dev}
\label{app:more-visuals-flux}

\begin{figure}[H]
    \centering
    \includegraphics[
        width=\textwidth,
        height=0.87\textheight,
        keepaspectratio,
        clip
    ]{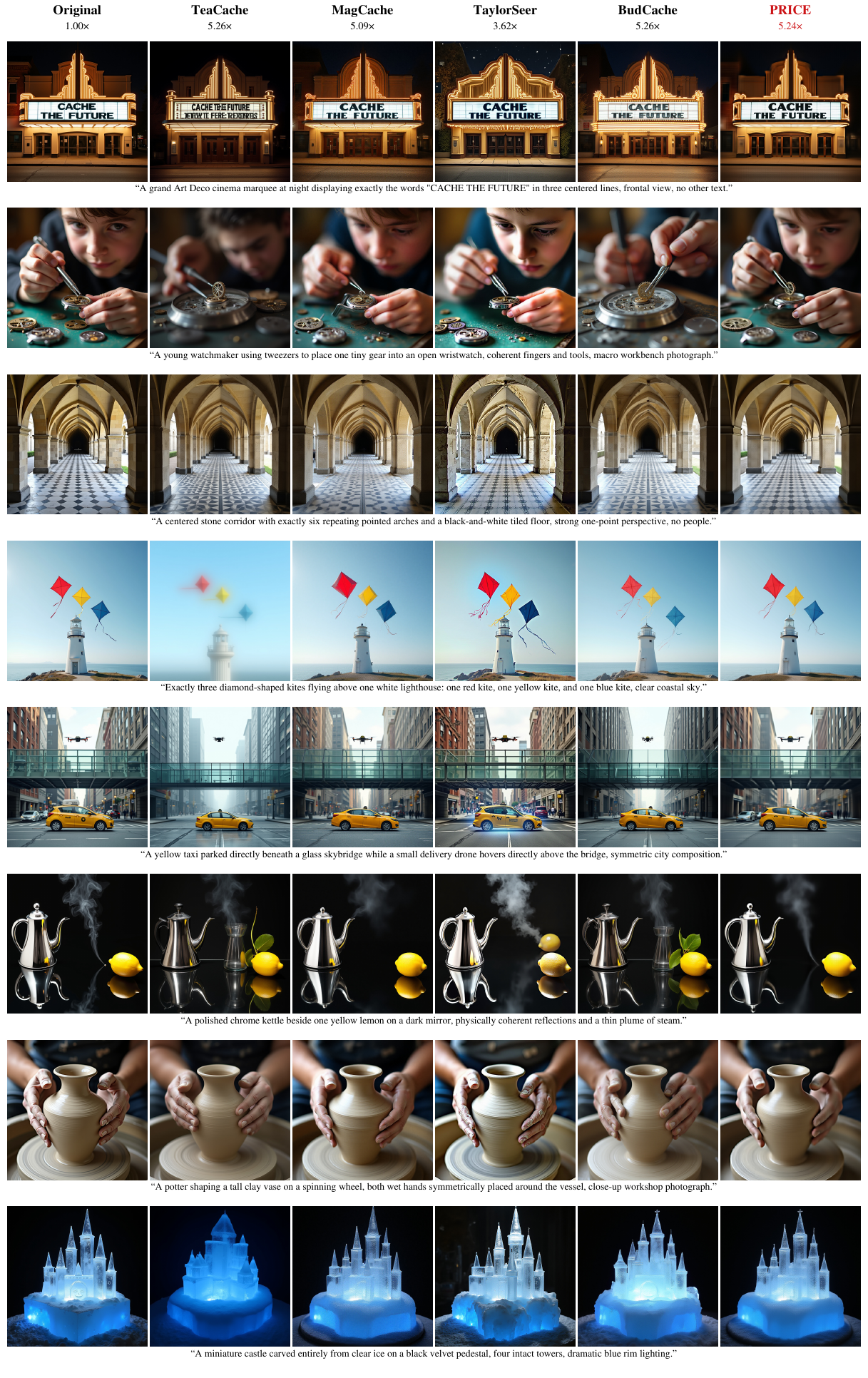}
    \caption{Additional qualitative comparisons on FLUX.1-dev at
    $B=9$ (NFE${}=9$). All methods use the same prompt and initial noise;
    Original denotes the corresponding 50-step full-computation reference.}
    \label{fig:appendix-flux-b9}
\end{figure}

\clearpage
\begin{figure}[H]
    \centering
    \includegraphics[
        width=\textwidth,
        height=0.94\textheight,
        keepaspectratio,
        clip
    ]{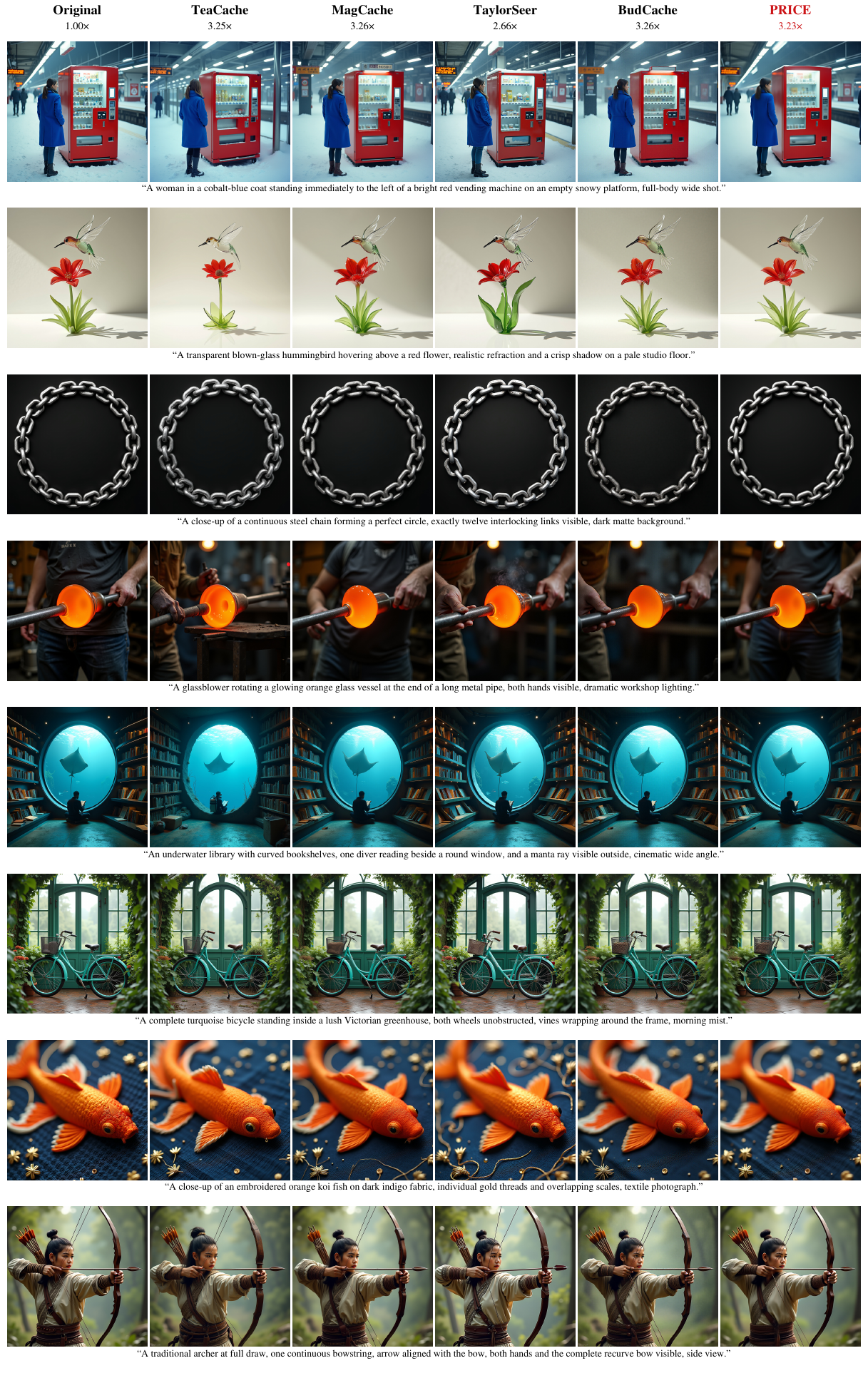}
    \caption{Additional qualitative comparisons on FLUX.1-dev at
    $B=15$ (NFE${}=15$). All methods use the same prompt and initial noise;
    Original denotes the corresponding 50-step full-computation reference.}
    \label{fig:appendix-flux-b15}
\end{figure}

\clearpage
\begin{figure}[H]
    \centering
    \includegraphics[
        width=\textwidth,
        height=0.94\textheight,
        keepaspectratio,
        clip
    ]{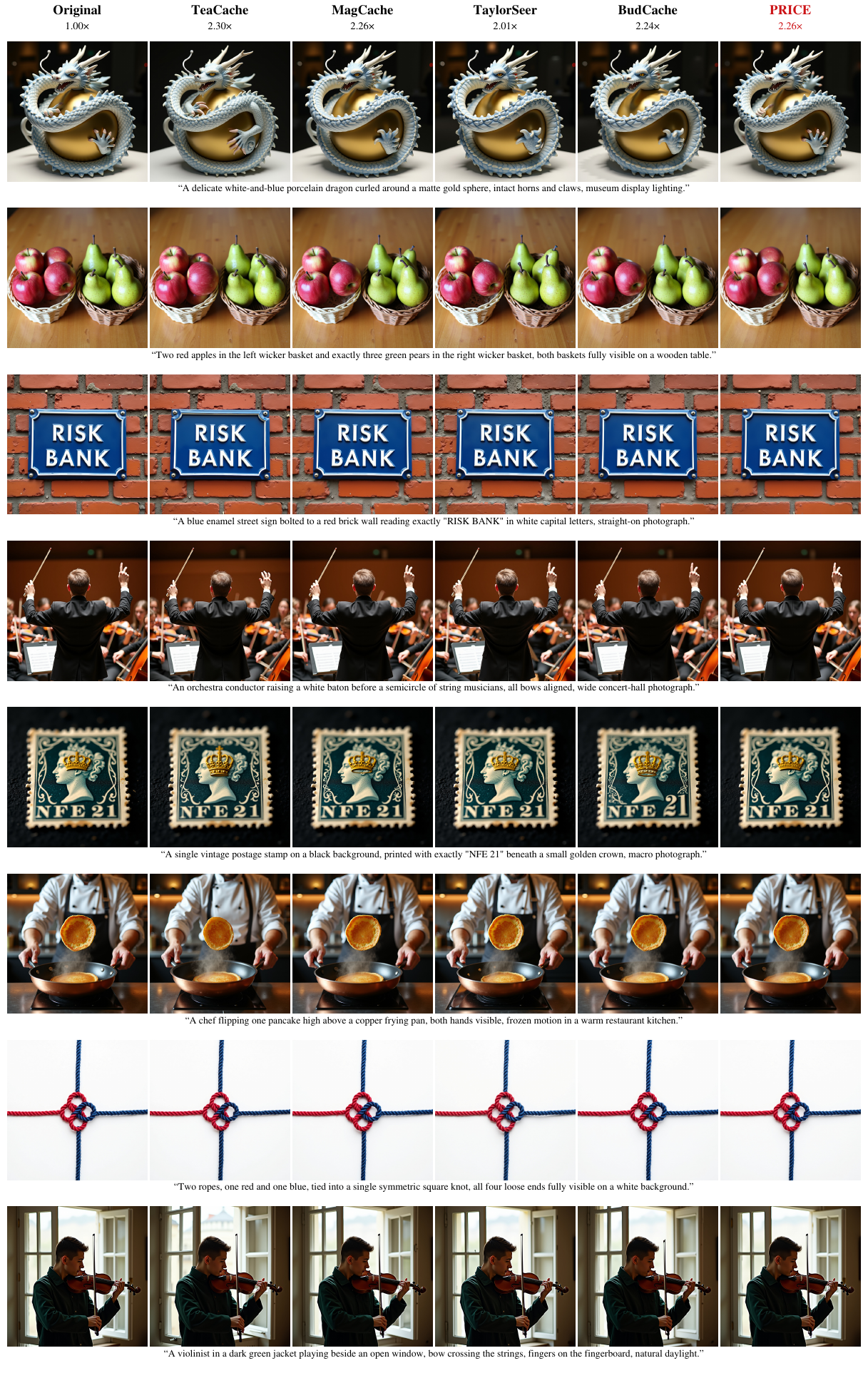}
    \caption{Additional qualitative comparisons on FLUX.1-dev at
    $B=21$ (NFE${}=21$). All methods use the same prompt and initial noise;
    Original denotes the corresponding 50-step full-computation reference.}
    \label{fig:appendix-flux-b21}
\end{figure}

\clearpage
\subsection{Wan2.1}
\label{app:more-visuals-wan}

\begin{figure}[H]
    \centering
    \includegraphics[
        width=\textwidth,
        height=0.90\textheight,
        keepaspectratio,
        trim=70bp 45bp 95bp 18bp,
        clip
    ]{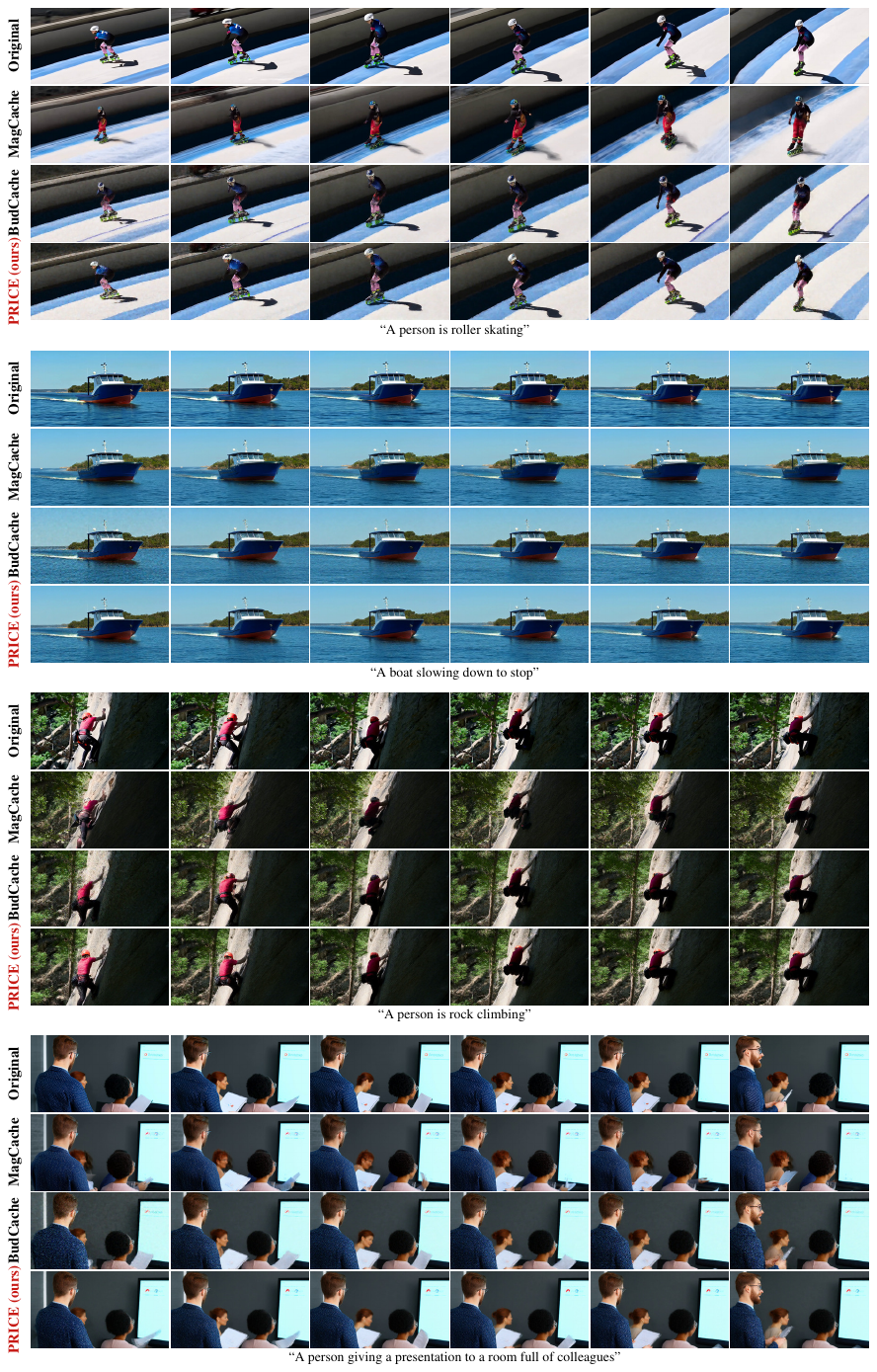}
    \caption{Additional qualitative comparisons on Wan2.1 at
    $B=13$ (NFE${}=13$), showing six uniformly sampled frames. All methods
    use the same prompt and initial noise; Original denotes the corresponding
    50-step full-computation reference.}
    \label{fig:appendix-wan-b13}
\end{figure}

\clearpage
\begin{figure}[H]
    \centering
    \includegraphics[
        width=\textwidth,
        height=0.94\textheight,
        keepaspectratio,
        trim=70bp 45bp 95bp 18bp,
        clip
    ]{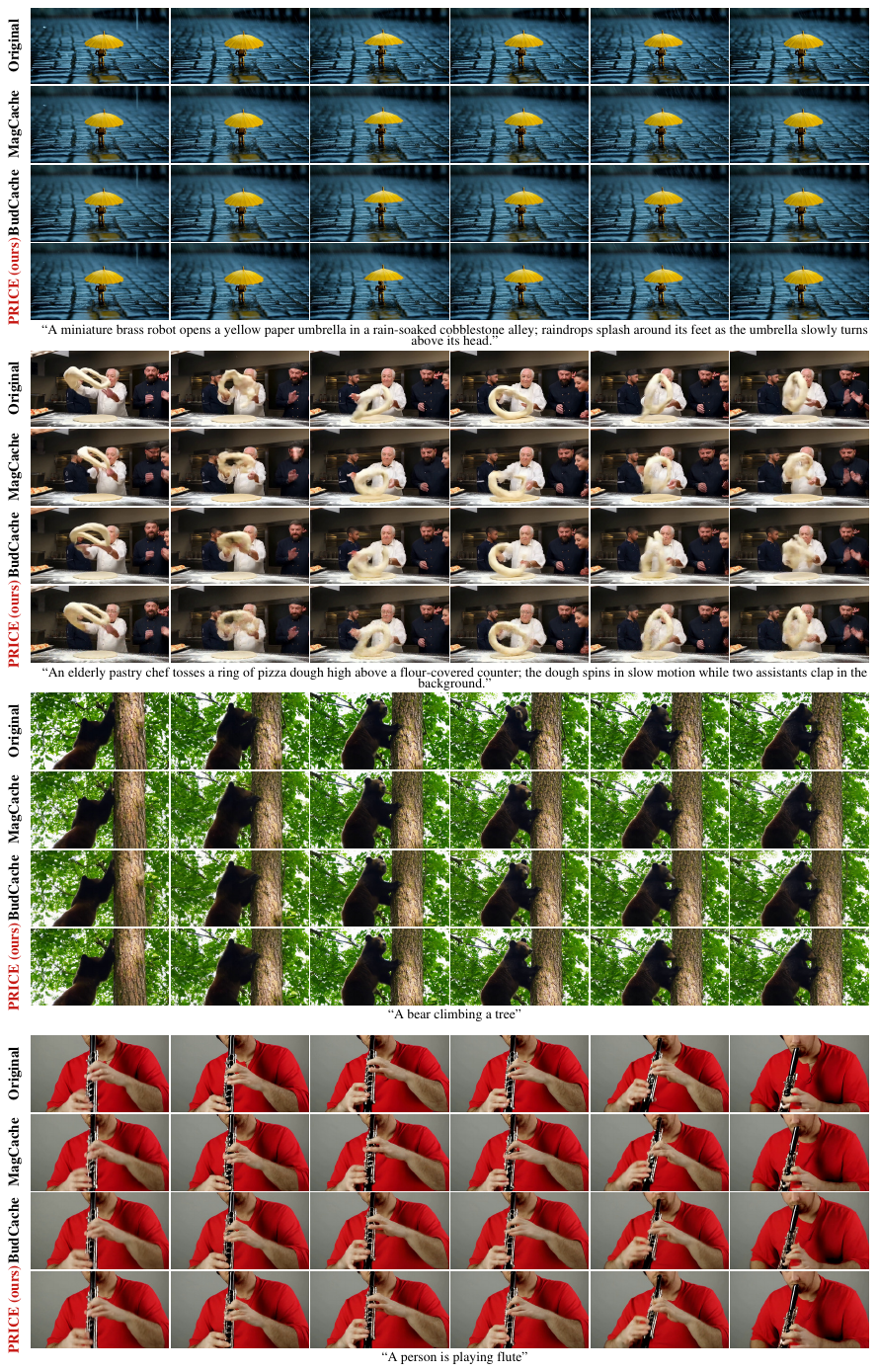}
    \caption{Additional qualitative comparisons on Wan2.1 at
    $B=21$ (NFE${}=21$), showing six uniformly sampled frames. All methods
    use the same prompt and initial noise; Original denotes the corresponding
    50-step full-computation reference.}
    \label{fig:appendix-wan-b21}
\end{figure}

\clearpage
\subsection{Qwen-Image}
\label{app:more-visuals-qwen}

\begin{figure}[H]
    \centering
    \includegraphics[
        width=\textwidth,
        height=0.90\textheight,
        keepaspectratio
    ]{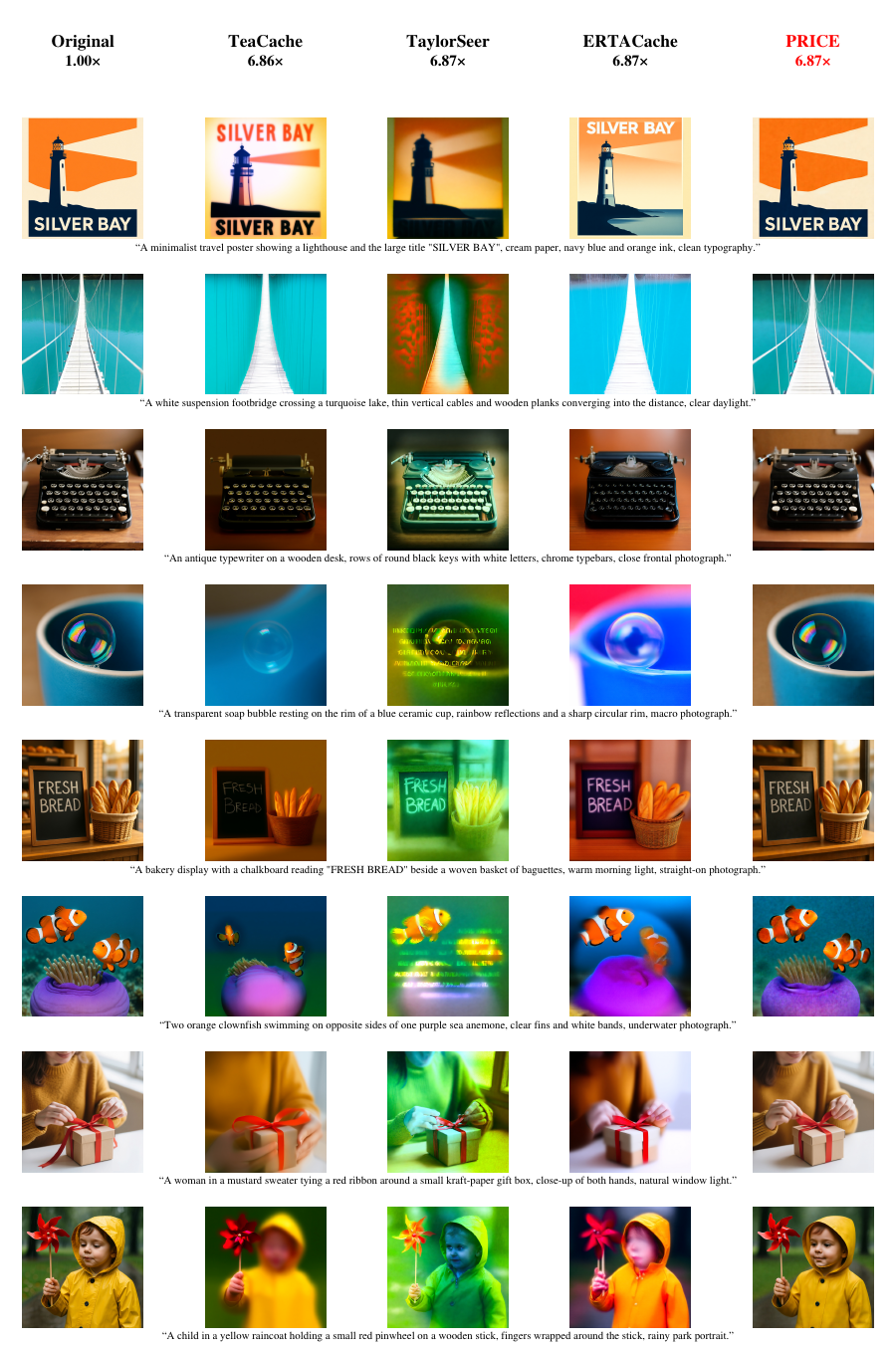}
    \caption{Additional qualitative comparisons on Qwen-Image at
    $B=7$ (mean NFE${}=7$). All methods use the same prompt and initial noise;
    Original denotes the corresponding 50-step full-computation reference.}
    \label{fig:appendix-qwen-b7}
\end{figure}

\clearpage
\begin{figure}[H]
    \centering
    \includegraphics[
        width=\textwidth,
        height=0.94\textheight,
        keepaspectratio
    ]{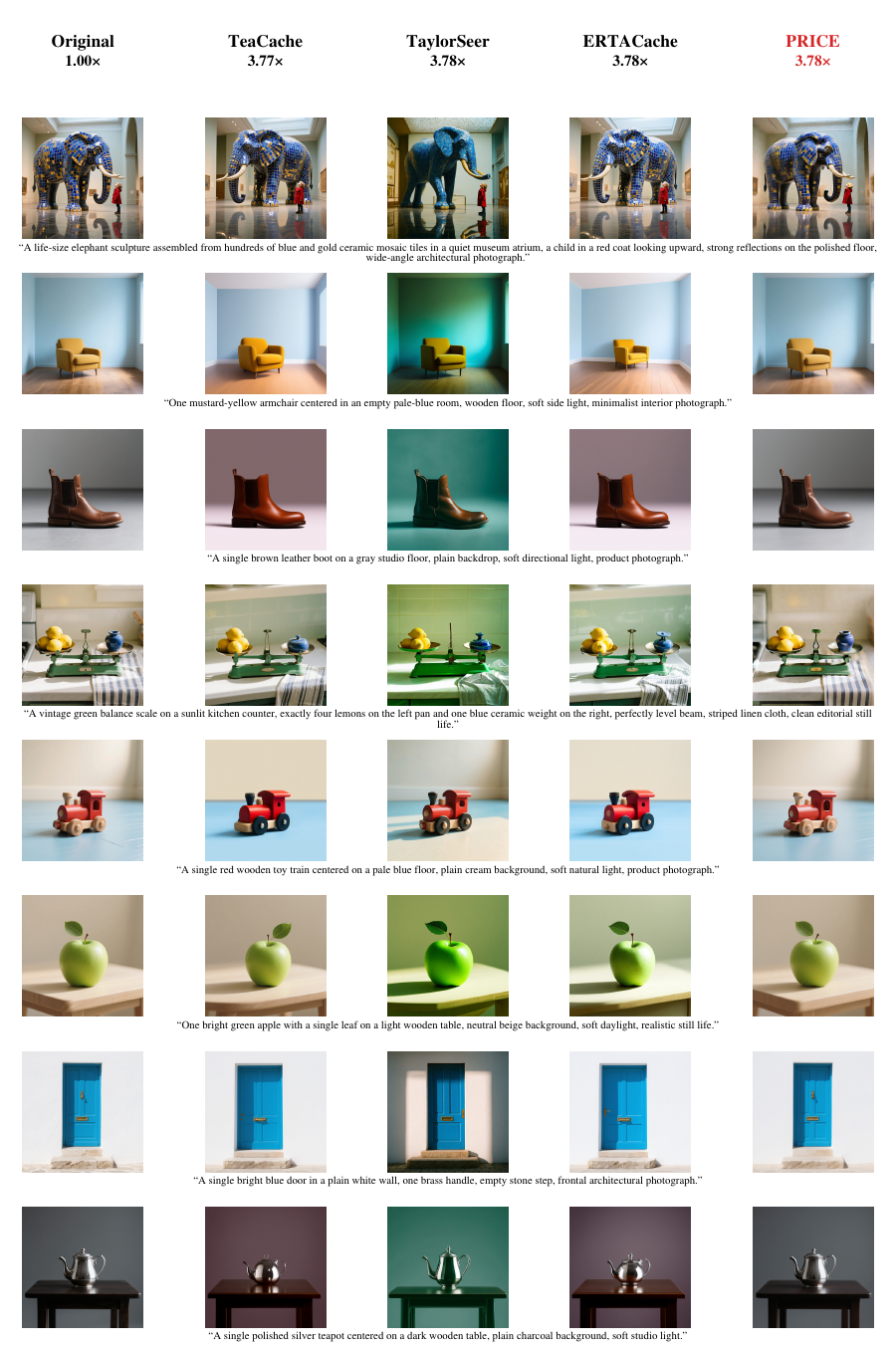}
    \caption{Additional qualitative comparisons on Qwen-Image at
    $B=13$ (mean NFE${}=13$). All methods use the same prompt and initial noise;
    Original denotes the corresponding 50-step full-computation reference.}
    \label{fig:appendix-qwen-b13}
\end{figure}

\end{document}